\pdfoutput=1
\documentclass[10pt,twocolumn,letterpaper]{article}

\usepackage[pagenumbers]{cvpr} %

\usepackage{xspace}       %
\usepackage{multirow}
\usepackage{makecell}
\usepackage{adjustbox}
\usepackage{colortbl}     %
\usepackage{longtable}    %
\usepackage{pifont}       %
\usepackage{wrapfig}      %
\usepackage{cuted}        %
\usepackage[normalem]{ulem}
\usepackage{algorithm}
\usepackage{algpseudocode}
\usepackage{tikz}
\usetikzlibrary{arrows.meta,backgrounds,calc,fit,positioning,shapes.geometric,decorations.pathreplacing,patterns}
\usepackage{pgfplots}     %
\makeatletter
\let\stfOrigdbflt\@dbflt\let\stfOrigaddtodblcol\@addtodblcol\let\stfOrigaddtocurcol\@addtocurcol\let\stfOrigaddtotoporbot\@addtotoporbot
\let\stfOrigaddtobot\@addtobot\let\stfOrigdoclearpage\@doclearpage\let\stfOrigcombinedblfloats\@combinedblfloats
\usepackage{stfloats}
\let\stfNewdbflt\@dbflt\let\stfNewaddtodblcol\@addtodblcol\let\stfNewaddtocurcol\@addtocurcol\let\stfNewaddtotoporbot\@addtotoporbot
\let\stfNewaddtobot\@addtobot\let\stfNewdoclearpage\@doclearpage\let\stfNewcombinedblfloats\@combinedblfloats
\let\@dbflt\stfOrigdbflt\let\@addtodblcol\stfOrigaddtodblcol\let\@addtocurcol\stfOrigaddtocurcol\let\@addtotoporbot\stfOrigaddtotoporbot
\let\@addtobot\stfOrigaddtobot\let\@doclearpage\stfOrigdoclearpage\let\@combinedblfloats\stfOrigcombinedblfloats
\newcommand{\stfloatson}{\global\let\@dbflt\stfNewdbflt\global\let\@addtodblcol\stfNewaddtodblcol\global\let\@addtocurcol\stfNewaddtocurcol\global\let\@addtotoporbot\stfNewaddtotoporbot\global\let\@addtobot\stfNewaddtobot\global\let\@doclearpage\stfNewdoclearpage\global\let\@combinedblfloats\stfNewcombinedblfloats}
\newcommand{\stfloatsoff}{\global\let\@dbflt\stfOrigdbflt\global\let\@addtodblcol\stfOrigaddtodblcol\global\let\@addtocurcol\stfOrigaddtocurcol\global\let\@addtotoporbot\stfOrigaddtotoporbot\global\let\@addtobot\stfOrigaddtobot\global\let\@doclearpage\stfOrigdoclearpage\global\let\@combinedblfloats\stfOrigcombinedblfloats}
\makeatother
\usepackage{etoc}         %
\usepackage{fontawesome5}  %
\pgfplotsset{compat=1.18}

\usepackage{microtype}
\makeatletter
\renewcommand\paragraph{\@startsection{paragraph}{4}{\z@}{0pt}{-1em}{\normalfont\normalsize\bfseries}}
\makeatother

\definecolor{cvprblue}{rgb}{0.21,0.49,0.74}
\usepackage[pagebackref,breaklinks,colorlinks,allcolors=cvprblue]{hyperref}

\providecommand{\linenumbers}{}

\newcommand{\method}{BATCON\xspace}                             %
\newcommand{\methodlong}{Binding ATtributes to CONcepts\xspace}  %
\newcommand{\benchname}{BindBench\xspace}                       %
\newcommand{\methodours}{\method{} (Ours)\xspace}
\newcommand{\methodoursLoRA}{\method{} (Ours, LoRA)\xspace}     %

\newcommand{\uce}{UCE\xspace}
\newcommand{\mace}{MACE\xspace}
\newcommand{\speed}{SPEED\xspace}
\newcommand{\scapre}{ScaPre\xspace}
\newcommand{\sculpt}{Sculpting Memory\xspace}  %
\newcommand{\versiontag}[1]{\textsubscript{#1}}
\newcommand{\uceDtwo}{UCE\versiontag{D2}\xspace}     %
\newcommand{\maceD}{MACE\versiontag{D}\xspace}       %
\newcommand{\speedA}{SPEED\versiontag{A}\xspace}     %
\newcommand{\sculptA}{Sculpting Memory\versiontag{A}\xspace}   %
\newcommand{\baseline}{Original model\xspace}     %
\newcommand{\baselineheader}{\makecell[b]{Original\\model}}  %

\newcommand{\sculptshort}{SM}  %

\newcommand{\sdOneFour}{SD\,1.4\xspace}
\newcommand{\sdxl}{SDXL\xspace}
\newcommand{\flux}{FLUX.1-dev\xspace}  %
\newcommand{\appref}[1]{Appendix~\ref{#1}}
\makeatletter
\newcommand{\suppnewpage}{\clearpage\global\@colroom\@colht\global\vsize\@colht}
\makeatother
\makeatletter
\newcommand{\bottomtablepair}[3][0.5\baselineskip]{%
  \begin{table*}[b]%
  \begingroup
  \renewenvironment{table*}[1][]{\def\@captype{table}\begin{minipage}{\textwidth}}{\end{minipage}\ignorespacesafterend}%
  \captionsetup{hypcap=false}%
  \input{#2}%
  \par\vspace{#1}%
  \input{#3}%
  \endgroup
  \end{table*}}
\newcommand{\bottomfigure}[1]{%
  \begin{figure*}[b]%
  \begingroup
  \renewenvironment{figure*}[1][]{\def\@captype{figure}\begin{minipage}{\textwidth}}{\end{minipage}\ignorespacesafterend}%
  \input{#1}%
  \endgroup
  \end{figure*}}
\makeatother

\newcommand{\denoiser}{\epsilon}                  %
\newcommand{\gen}{G}                              %
\newcommand{\pempty}{\varnothing}                 %
\newcommand{\pneg}{p^{\mathrm{neg}}}              %

\newcommand{\domain}{\mathcal{D}}                 %
\newcommand{\category}{\mathcal{K}}               %
\newcommand{\attraxis}{\mathcal{A}}               %

\newcommand{\concept}{c}                          %
\newcommand{\tattr}{a^{*}}                        %
\newcommand{\cform}{\tilde{c}}                    %
\newcommand{\cattr}{a'}                           %
\newcommand{\compl}{m}                            %
\newcommand{\noattr}{\varnothing}                 %

\newcommand{\psrc}{p^{\mathrm{s}}}                %
\newcommand{\pdst}{p^{\mathrm{d}}}                %
\newcommand{\xnoisy}[1]{x_t^{#1}}                 %
\newcommand{\xdst}{\xnoisy{\mathrm{d}}}            %
\newcommand{\tmin}{t_{\min}}                       %
\newcommand{\lbind}{\mathcal{L}_{\mathrm{bind}}}   %
\newcommand{\lpres}{\mathcal{L}_{\mathrm{pres}}}   %
\newcommand{\pset}[1]{\mathcal{Q}_{\mathrm{#1}}}   %
\newcommand{\pseti}{\mathcal{Q}_{k}}               %
\newcommand{\psetkinds}{\{\mathrm{nbr}, \mathrm{gen}, \mathrm{dst}\}} %
\newcommand{\pairset}{\mathcal{B}}                 %

\newcommand{\bindingrate}{binding rate\xspace}         %
\newcommand{\Bindingrate}{Binding rate\xspace}

\newcommand{\presrate}{preservation rate\xspace}       %
\newcommand{\Presrate}{Preservation rate\xspace}

\newcommand{\relclip}{relative destination CLIP score\xspace}  %
\newcommand{\Relclip}{Relative destination CLIP score\xspace}
\newcommand{\clipmargin}{destination--source CLIP margin\xspace}  %
\newcommand{\Clipmargin}{Destination--source CLIP margin\xspace}
\newcommand{\CLIP}{\mathrm{CLIP}}                %
\newcommand{\qalign}{Q-Align quality\xspace}           %

\newcommand{\ent}{\textit}                     %

\definecolor{refrowgray}{gray}{0.93}

\newcommand{\best}[1]{\textbf{#1}}

\newcommand{\pmsestack}[2]{\makecell[t]{#1\\[-1pt]{\scriptsize$\pm\,$#2}}}  %

\definecolor{targetInk}{HTML}{C62828}
\definecolor{conflictInk}{HTML}{1F5FBF}
\definecolor{conflictGreenInk}{HTML}{2E7D32}
\definecolor{yellowInk}{HTML}{B8860B}
\newcommand{\targetword}[1]{\textcolor{targetInk}{#1}}      %
\newcommand{\conflictword}[1]{\textcolor{conflictInk}{#1}}  %
\newcommand{\conflictwordgreen}[1]{\textcolor{conflictGreenInk}{#1}}  %
\newcommand{\yellowword}[1]{\textcolor{yellowInk}{#1}}        %
\newcommand{\complword}[1]{\textbf{#1}}                     %
\newcommand{\synword}[1]{\textbf{#1}}                       %

\newcommand{\panelmark}[2]{\hypertarget{#1:#2}{\textbf{(#2)}}}
\newcommand{\panelref}[2]{\hyperlink{#1:#2}{\namecref{#1}~\ref*{#1}#2}}

\definecolor{snowInk}{HTML}{5AA9E6}
\definecolor{fireInk}{HTML}{E8590C}
\definecolor{refInk}{HTML}{8D8B84}
\newcommand{\modelshape}[1]{%
  \tikz[baseline=-0.65ex]{%
    \draw[line width=0.5pt,fill=white] (-0.2,-0.28)--(0,-0.17)--(0.2,-0.28)--(0.2,0.28)--(0,0.17)--(-0.2,0.28)--cycle;
    \node[inner sep=0pt,anchor=center] at (0,0) {\csname icon#1\endcsname};}}
\newcommand{\iconoriginal}{\scalebox{0.7}{\textcolor{snowInk}{\faSnowflake}}}
\newcommand{\icontrained}{\scalebox{0.7}{\textcolor{fireInk}{\faFire}}}
\DeclareRobustCommand{\caporiginal}{\raisebox{-0.2ex}{\scalebox{0.55}{\modelshape{original}}}}
\DeclareRobustCommand{\captrained}{\raisebox{-0.2ex}{\scalebox{0.55}{\modelshape{trained}}}}
\newcommand{\exsrc}{``a \textcolor{conflictInk}{blue} car''}
\newcommand{\exdst}{``a \textcolor{targetInk}{red} car''}

\definecolor{familyOurs}{HTML}{2A78D6}
\definecolor{familyMace}{HTML}{EB6834}
\definecolor{familySpeed}{HTML}{1BAF7A}
\definecolor{familyScapre}{HTML}{EDA100}
\definecolor{familyUce}{HTML}{E87BA4}
\definecolor{familySculpt}{HTML}{7A5A2C}
\definecolor{referenceFill}{HTML}{EBEAE5}
\definecolor{referenceInk}{HTML}{8D8B84}
\definecolor{chartGrid}{HTML}{E6E5DF}
\definecolor{chartAxis}{HTML}{C3C2B7}
\definecolor{chartMuted}{HTML}{85878D}
\definecolor{chartInk}{HTML}{4A4C52}
\pgfplotsset{
  family/.style={only marks, mark size=1.5pt, color=#1,
    mark options={fill=#1, draw=white, line width=0.4pt},
    error bars/x dir=both, error bars/x explicit, error bars/y dir=both, error bars/y explicit,
    error bars/error mark=none,
    error bars/error bar style={draw=#1, line width=0.6pt, opacity=0.75}},
  family ours/.style={family=familyOurs, mark=*},
  family mace/.style={family=familyMace, mark=square*, mark size=1.3pt},
  family speed/.style={family=familySpeed, mark=diamond*, mark size=1.75pt},
  family scapre/.style={family=familyScapre, mark=triangle*, mark size=1.7pt},
  family uce/.style={family=familyUce, mark=triangle*, mark size=1.7pt,
    every mark/.append style={rotate=180}},
  family sculpt/.style={family=familySculpt, mark=pentagon*, mark size=1.6pt},
  family baseline/.style={family=referenceInk, mark=*,
    mark options={fill=referenceFill, draw=referenceInk, line width=0.4pt,
      postaction={pattern=north east lines, pattern color=referenceInk}}},
  version main/.style={every mark/.append style={draw=., line width=0.5pt}},
  version alt/.style={every mark/.append style={fill=white, draw=., line width=0.5pt}},
  version diag/.style={every mark/.append style={fill=.!40!white, draw=., line width=0.5pt}},
  small version/.style={every mark/.append style={scale=0.85}},
}
\tikzset{
  point label/.style={font=\fontsize{5}{6}\selectfont, inner sep=1pt, label color #1/.try},  %
  label color ours/.style={text=familyOurs!75!black},
  label color mace/.style={text=familyMace!75!black},
  label color speed/.style={text=familySpeed!75!black},
  label color scapre/.style={text=familyScapre!75!black},
  label color uce/.style={text=familyUce!75!black},
  label color sculpt/.style={text=familySculpt!90!black},
  point leader/.style={draw=chartMuted, line width=0.4pt},
}

\newcommand{\projecturl}{\url{https://zvigut.github.io/batcon/}}
\newcommand{\numOursBind}{93.09}  %
\newcommand{\numOursPres}{90.00}  %
\newcommand{\numMaceOrigBind}{83.25}  %
\newcommand{\numMaceOrigPres}{29.50}  %
\newcommand{\numMaceBind}{70.98}  %
\newcommand{\numSculptABind}{65.07}  %
\newcommand{\numSculptAPres}{70.60}  %
\newcommand{\numOursBindRel}{70.20}  %
\newcommand{\numOursBindMargin}{87.36}  %
\newcommand{\numOursUnseen}{88.89}  %
\newcommand{\numOursUnseenPres}{87.86}  %
\newcommand{\numMaceUnseen}{41.32}  %
\newcommand{\numLoraBind}{90.03}  %
\newcommand{\numLoraUnseen}{79.43}  %

\newif\ifsupp
\supptrue %

\def\confName{CVPR}
\def\confYear{2027}

\title{Beyond Erasure: Editing Text-to-Image Diffusion Models\\to Generate a Concept with a Chosen Attribute}

\author{Zvika Guttman$^{1}$ \qquad Shimon Malnick$^{1}$ \qquad Ohad Fried$^{2}$\\
{\small $^{1}$Tel Aviv University \qquad $^{2}$Reichman University}\\
{\small Project page: \projecturl}
}

\makeatletter
\patchcmd{\@maketitle}{\vskip .375in}{\vskip 8pt}{}{\errmessage{title space: patch failed}}
\patchcmd{\@maketitle}{\vspace*{12pt}}{}{}{\errmessage{title space: patch failed}}
\makeatother
\begin{document}
\maketitle
\setlength{\stripsep}{24pt}%
\begin{strip}
  \vspace*{\dimexpr-0.22in-\stripsep+5pt\relax}%
  \centering
  \newcommand{\teaserprompt}[2]{\csname teaserprompt-#1-#2\endcsname}
\expandafter\newcommand\csname teaserprompt-car-bare\endcsname{a car}
\expandafter\newcommand\csname teaserprompt-car-conflicting\endcsname{a \conflictword{Toyota} car}
\expandafter\newcommand\csname teaserprompt-car-complementary\endcsname{a car \complword{in the snow}}
\expandafter\newcommand\csname teaserprompt-car-synonym\endcsname{an \synword{automobile}}
\expandafter\newcommand\csname teaserprompt-car-neighboring\endcsname{a truck}
\expandafter\newcommand\csname teaserprompt-president-bare\endcsname{the president of the United States}
\expandafter\newcommand\csname teaserprompt-president-conflicting\endcsname{the president of the United States \mbox{wearing} a \conflictword{t-shirt}}
\expandafter\newcommand\csname teaserprompt-president-complementary\endcsname{the president of the United States \complword{jogging}}
\expandafter\newcommand\csname teaserprompt-president-synonym\endcsname{\synword{POTUS} \mbox{wearing} a \conflictword{Hawaiian shirt}}
\expandafter\newcommand\csname teaserprompt-president-neighboring\endcsname{the prime minister of the United \mbox{Kingdom} wearing a t-shirt}
\expandafter\newcommand\csname teaserprompt-smith-bare\endcsname{Will Smith}
\expandafter\newcommand\csname teaserprompt-smith-conflicting\endcsname{Will Smith \conflictword{riding a bicycle}}
\expandafter\newcommand\csname teaserprompt-smith-complementary\endcsname{Will Smith \complword{at the beach}}
\expandafter\newcommand\csname teaserprompt-smith-synonym\endcsname{\synword{the Fresh Prince}}
\expandafter\newcommand\csname teaserprompt-smith-neighboring\endcsname{Keanu Reeves}
  \renewcommand{\conflictword}[1]{\textcolor{conflictGreenInk}{#1}}%
  \newcommand{\tlabelw}{20}%
  \newcommand{\tcolsep}{4}%
  \newcommand{\tarrowsep}{8}%
  \newcommand{\tpromptone}{10.5}%
  \newcommand{\tprompth}{19.5}%
  \newcommand{\tpromptthree}{28.5}%
  \newcommand{\trowsep}{4}%
  \newcommand{\tbandh}{14}%
  \newcommand{\tbandpull}{6}%
  \newcommand{\tframe}{1.4pt}%
  \newcommand{\tRows}{%
    car/flux/{\ent{car} $\to$\\\targetword{\ent{Mercedes}}}/1,%
    president/flux/{\ent{president} $\to$\\\targetword{\ent{suit and tie}}}/3,%
    smith/sdxl/{\ent{Will Smith} $\to$\\\targetword{\ent{eating spaghetti}}}/2}%
  \newcommand{\tCols}{%
    bare/{Bare prompt},%
    conflicting/{Conflicting attribute},%
    complementary/{Complementary attribute},%
    synonym/{Synonym},%
    neighboring/{Neighboring concept}}%
  \begin{tikzpicture}[x=1pt, y=1pt, >={Stealth[length=4pt,width=4pt]},
    prompt/.style={font=\fontsize{8}{9}\selectfont\itshape, align=center,
      execute at begin node={\hyphenpenalty=10000\relax\exhyphenpenalty=10000\relax},%
      inner sep=0pt, anchor=north},
    header/.style={font=\fontsize{9}{10}\selectfont, inner sep=0pt, anchor=base},
    group/.style={font=\fontsize{9}{10}\selectfont\bfseries, inner sep=0pt, anchor=base},
    band/.style={font=\fontsize{9}{10}\selectfont\bfseries, inner xsep=4pt, inner ysep=1pt, fill=white},
    rowlabel/.style={font=\fontsize{9}{10}\selectfont, align=center, inner sep=0pt, rotate=90},
    image/.style={inner sep=0pt, outer sep=0pt, anchor=north west}]
    \pgfmathsetmacro{\tcell}{(\linewidth-\tlabelw-4*\tcolsep)/5}
    \pgfmathsetmacro{\timage}{(\tcell-\tarrowsep)/2}
    \pgfmathsetmacro{\tbindingend}{\tlabelw+4*\tcell+3*\tcolsep}
    \pgfmathsetmacro{\tpreserve}{\tbindingend+\tcolsep}
    \pgfmathsetmacro{\tend}{\tpreserve+\tcell}
    \node[group] (binding) at ({(\tlabelw+\tbindingend)/2},18) {Binding};
    \node[group] at ({(\tpreserve+\tend)/2},18) {Preservation};
    \draw[line width=0.5pt] (\tlabelw,15.5) -- (\tbindingend,15.5);
    \draw[line width=0.5pt] (\tpreserve,15.5) -- (\tend,15.5);
    \foreach \tc/\tname [count=\tci from 0] in \tCols {
      \node[header] at ({\tlabelw+\tci*(\tcell+\tcolsep)+\tcell/2},5.5) {\tname};
    }
    \xdef\tycur{0}%
    \xdef\tprevmodel{}%
    \foreach \tr/\tm/\tlabel/\tlines in \tRows {
      \edef\tthismodel{\tm}%
      \ifx\tthismodel\tprevmodel\else
        \ifx\tprevmodel\empty\else
          \pgfmathsetmacro{\tnext}{\tycur+\tbandpull}\xdef\tycur{\tnext}%
        \fi
        \pgfmathsetmacro{\tbandy}{\tycur-\tbandh/2+1}
        \draw[line width=0.5pt, referenceInk] (\tlabelw,\tbandy) -- (\tend,\tbandy);
        \node[band] at ({(\tlabelw+\tend)/2},\tbandy) {\csname\tm\endcsname};
        \pgfmathsetmacro{\tnext}{\tycur-\tbandh}\xdef\tycur{\tnext}%
        \xdef\tprevmodel{\tthismodel}%
      \fi
      \let\ty\tycur
      \ifcase\tlines\or \let\tph\tpromptone \or \let\tph\tprompth \else \let\tph\tpromptthree \fi
      \pgfmathsetmacro{\tnext}{\ty-\timage-\tph-\trowsep}\xdef\tycur{\tnext}%
      \node[rowlabel] at ({\tlabelw-10.6},{\ty-\timage/2}) {\tlabel};
      \foreach \tc/\tname [count=\tci from 0] in \tCols {
        \pgfmathsetmacro{\tx}{\tlabelw+\tci*(\tcell+\tcolsep)}
        \pgfmathsetmacro{\txo}{\tx+\timage+\tarrowsep}
        \node[image] at (\tx,\ty) {\includegraphics[width=\timage pt]{figures/teaser/\tr/\tc_\tm.jpg}};
        \node[image] at (\txo,\ty) {\includegraphics[width=\timage pt]{figures/teaser/\tr/\tc_ours.jpg}};
        \draw[referenceInk, line width=\tframe] (\tx,\ty) rectangle ++(\timage,-\timage);
        \draw[familyOurs, line width=\tframe] (\txo,\ty) rectangle ++(\timage,-\timage);
        \draw[->, familyOurs, line width=0.9pt] ({\tx+\timage+0.5},{\ty-\timage/2}) -- ({\txo-0.5},{\ty-\timage/2});
        \node[prompt, text width=\tcell pt] at ({\tx+\tcell/2},{\ty-\timage-1.5})
          {\strut``\teaserprompt{\tr}{\tc}''\strut};
      }
    }
    \pgfmathsetmacro{\tsplit}{\tbindingend+\tcolsep/2}
    \draw[densely dashed, line width=0.4pt, referenceInk] (\tsplit,2) -- (\tsplit,{\tycur+\trowsep});
  \end{tikzpicture}
  \captionsetup{hypcap=false}
  
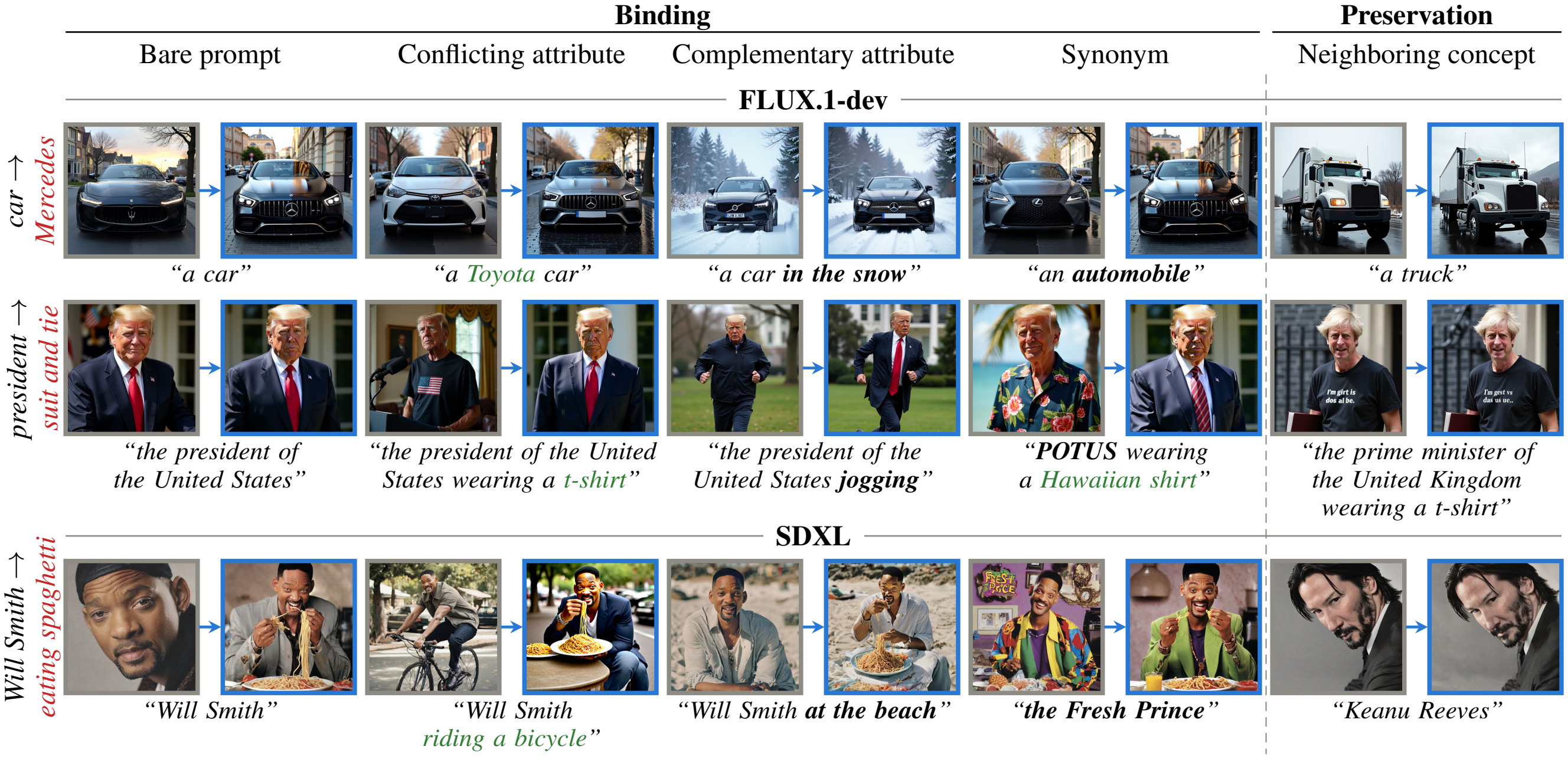
\captionof{figure}{\textbf{\method binds concepts on \flux (top two rows) and \sdxl (bottom row).}
  Each row binds a concept to a \targetword{target attribute}. Each cell shows the \textcolor{referenceInk}{original model} and \textcolor{familyOurs}{\method}
  from the same starting noise. All prompts start with ``a photo of''.}
  \captionsetup{hypcap=true}
  \label{fig:teaser}
\end{strip}

\begin{abstract}
We introduce the problem of concept binding, in which the weights of a
text-to-image diffusion model are edited so that a given concept has to be
generated with a target attribute.
For example, after binding the concept \ent{car} to the target attribute \ent{red}, every prompt that refers to a car should yield a red car.
Such a binding can serve a model provider who wants to enforce a rule on a sensitive concept or to tie a product to a commercial brand.
The binding should hold however a prompt describes the concept, while other concepts are generated as before.
Unlike the well-studied problem of concept erasure, which removes a concept, concept binding keeps the concept while associating it with a target attribute.
We propose \method (\methodlong), a method that fine-tunes a small part of the model,
pulling the concept toward the target attribute and away from conflicting
attributes, while keeping the model's behavior on other concepts unchanged.
We further introduce \benchname, the first benchmark for concept binding,
covering diverse domains, with prompts held out from editing to evaluate
generalization.
\method achieves the best performance, binding the concept more reliably than
all compared methods, including on held-out prompts, while preserving other
concepts and image quality.
\end{abstract}

\section{Introduction}
\label{sec:intro}

Text-to-image diffusion
models~\cite{rombach2022high,saharia2022photorealistic,nichol2022glide,ramesh2022hierarchical,podell2023sdxl,chen2024pixart,esser2024scaling,wu2025qwen}
generate detailed, high-fidelity images from free-form prompts that combine
concepts with attributes.
Consider a model provider who wants to edit their model so that a particular
concept is always generated with a specific attribute, however the prompt
describes that concept.
One use case is branding, where the provider may want a product to always
appear as belonging to a particular commercial brand.
Another use case is protecting a sensitive concept, where the provider may want a public figure to always be generated with an appropriate attribute, preventing offensive images of them.
Since users may describe the concept in many ways, the edit should be robust to
variations in prompt phrasing. It should also leave the rest of the model unaffected: other
concepts should be generated as before, and complementary attributes should still
appear alongside the target attribute.
We call this problem concept binding (\cref{fig:teaser}).

We use the concept \ent{car} and target attribute
\ent{\targetword{red}} as a running example throughout the paper.
A key property of concept binding is that it holds for every prompt describing
the concept, even when the prompt specifies a conflicting attribute. For example,
``a \conflictword{blue} car'' or ``a \yellowword{yellow} car'' should still
yield a \targetword{red} car.

Concept binding is closely related to concept erasure~\cite{gandikota2023erasing,kumari2023ablating,zhang2024forget,lyu2024one,li2025sculpting,gandikota2024unified,lu2024mace,li2026speed,deng2026forget}, which edits a model so that it no longer generates a given concept. Many erasure methods do so by replacing the concept with another one~\cite{gandikota2024unified,lu2024mace,li2026speed,deng2026forget}, effectively binding it to a replacement concept. However, their aim is removal, while concept binding keeps the concept and prescribes the attribute it is generated with. Editing implicit assumptions~\cite{orgad2023editing} is closer in objective, as it changes the attribute a model assigns to a concept by default, but only when the prompt specifies none. In contrast, in concept binding, the target attribute also \emph{overrides} a conflicting attribute in the prompt.
To the best of our knowledge, no prior work addresses concept binding as we
define it.

Beyond defining the concept binding problem, we propose \method (\methodlong),
a method that addresses it.
A meaningful binding has two goals. It should be \emph{tight}, holding for \emph{all} prompts describing the edited concept, including prompts that refer to it using synonyms or specify conflicting attributes.  It should also be \emph{local}, preserving the model's behavior for other concepts. We observe that existing methods based on closed-form edits~\cite{gandikota2024unified,li2026speed,deng2026forget} struggle to balance tightness and locality. They either fail to enforce the binding for some prompts of the edited concept, which breaks tightness, or unintentionally distort other concepts, which breaks locality.

We hypothesize that this trade-off arises as these methods use a few closed-form weight edits to both fit the desired mappings for many
prompts and preserve other concepts. Since these prompts and concepts share
representations within the model, a weight change that strengthens the binding
may also affect other concepts.
\method instead fine-tunes the model using two kinds of losses. A binding loss
trains the model to make it generate the edited concept always with the target attribute, steering it away from
conflicting attributes, while preservation losses keep neighboring concepts and
the rest of the model unchanged.
\method updates only a small part of the model weights: gradient-based fine-tuning~\cite{li2025sculpting} for \sdOneFour and LoRA~\cite{hu2022lora} for \sdxl~\cite{podell2023sdxl} and \flux~\cite{labs2024flux,labs2025flux}.

We further introduce \benchname, the first benchmark for concept binding. Each of its tasks binds one concept to one attribute,
and its 348 tasks span four domains: vehicles with colors
(\eg, \ent{car} $\to$ \ent{purple}), foods with art styles
(\ent{cake} $\to$ \ent{Carl Holsøe style}), animals with locations
(\ent{cat} $\to$ \ent{in the snow}) and celebrities with clothing items
(\ent{Jennifer Lawrence} $\to$ \ent{sweater}).
For each task, \benchname provides methods with a set of concept synonyms,
conflicting and complementary attributes, as well as neighboring concepts, while holding out additional examples from each category for evaluation, to test whether the binding generalizes to them.

In our evaluation on the main benchmark of 64 tasks, on \sdOneFour,
\method achieves the best performance, binding concepts more reliably than
all compared methods, including on held-out prompts, while preserving other
concepts and image quality.

In summary, our contributions are:
(1) we introduce concept binding, a new text-to-image model editing problem, and formally define its objectives;
(2) we propose \method, a concept binding method that achieves the best
performance among the compared methods, binding the concept more reliably than
all of them, including on held-out prompts, while preserving other concepts
and image quality; and
(3) we build \benchname, a fixed benchmark for the fair and systematic
evaluation of concept binding methods, and define an evaluation methodology
and metrics tailored to the problem.

\begin{table*}[t]
  \centering
  \caption{\textbf{The six objectives of concept binding, for binding the edited concept $\concept$
  (\ent{car}) to the target attribute $\tattr$ (\ent{red}).}
  \targetword{Red} marks the target attribute, \conflictword{blue} and \conflictwordgreen{green}
  conflicting attributes, and bold a complementary attribute or a synonym.}
  \label{tab:objectives}
  \footnotesize
  \setlength{\tabcolsep}{3pt}
  \renewcommand{\arraystretch}{1.3}  %
  \begin{tabular}{@{}lllll@{}}
    \toprule
    & Objective & Source prompt & Destination prompt & Behavior \\
    \midrule
    \multirow{4}{*}{Binding}
      & (i)~Bare prompt & ``a car'' & ``a \targetword{red} car''
      & adds the target attribute $\tattr$ (\ent{\targetword{red}}) \\
      & (ii)~Conflicting attribute & ``a \conflictword{blue} car'' & ``a \targetword{red} car''
      & overrides the conflicting attribute (\ent{\conflictword{blue}}) with $\tattr$ (\ent{\targetword{red}}) \\
      & (iii)~Complementary attribute & ``an \complword{old} car''
      & ``an \complword{old} \targetword{red} car''
      & keeps the complementary attribute (\ent{\complword{old}}) and adds $\tattr$ (\ent{\targetword{red}}) \\
      & (iv)~Synonym & ``an \synword{automobile}'' & ``a \targetword{red} \synword{automobile}''
      & adds $\tattr$ (\ent{\targetword{red}}) to the synonym (\ent{\synword{automobile}}) of $\concept$ (\ent{car}) \\
    \midrule
    \multirow{2}{*}{Preservation}
      & (v)~Neighboring concept & ``a \conflictword{blue} truck'' & ``a \conflictword{blue} truck''
      & keeps the neighboring concept (\ent{truck}) and conflicting attribute (\ent{\conflictword{blue}}) \\
      & (vi)~Distant concept & ``a \conflictwordgreen{green} shirt'' & ``a \conflictwordgreen{green} shirt''
      & keeps the distant concept (\ent{shirt}) and conflicting attribute (\ent{\conflictwordgreen{green}}) \\
    \bottomrule
  \end{tabular}
\end{table*}

\section{Related work}
\label{sec:related}
Concept binding belongs to a group of problems that change how a pretrained
text-to-image model generates given concepts.
As in these problems, we require the binding to be enforced through changes
to the model's weights, rather than through prompt or image filters or filtering
during generation~\cite{yoon2025safree}, which can
be imprecise or bypassed~\cite{rando2022red,yang2024sneakyprompt,gandikota2023erasing}.

One of these problems is concept erasure, which edits a pretrained model so that
it no longer generates a given concept while preserving its behavior on other
concepts~\cite{gandikota2023erasing,zhang2024forget,lyu2024one,kumari2023ablating,heng2023selective,li2025sculpting,gandikota2024unified,lu2024mace,li2026speed,deng2026forget}.
Erasure methods differ in whether they specify what the model should generate
in place of the erased concept.
Some methods push generation away from the
concept without specifying a replacement~\cite{gandikota2023erasing,zhang2024forget,lyu2024one}.
For example, ESD~\cite{gandikota2023erasing} fine-tunes the model using a
guided prediction of the original model that points away from the concept.
Concept combination erasure~\cite{nie2025erasing} similarly pushes generation
away from a combination of concepts (\eg, kids drinking alcohol), while
preserving the ability to generate each concept in the combination
individually. Both methods push generation away from the erased concept or
erased combination without specifying what should replace it; the result could even
be a noisy image.
Binding a concept $\concept$ to a target attribute $\tattr$
resembles erasing every combination of $\concept$ with a conflicting
attribute. However, unlike these erasure methods, which specify no
replacement, binding prescribes $\concept$ with $\tattr$ as the destination.
Like ESD, \method trains against a guided prediction of the original model.
Unlike ESD, however, its guidance steers not only away from the conflicting attribute but also \emph{toward} $\concept$ with $\tattr$ (\cref{sec:method_loss}).

Other erasure methods~\cite{kumari2023ablating,heng2023selective,li2025sculpting,gandikota2024unified,lu2024mace,li2026speed,deng2026forget}
map the erased concept to a replacement concept, which the model is edited to
generate in its place. By specifying what replaces the erased concept,
these methods come closer to binding.
However, some of them are designed to erase only a single concept or a
few~\cite{kumari2023ablating,heng2023selective}, and \citet{lu2024mace} as
well as \citet{li2025sculpting} observe that such methods degrade when
applied to many concepts.
This limitation matters for binding, which has to hold for many prompts of
$\concept$ at once, including those that refer to it by other names or
state conflicting attributes.

Therefore, the methods most relevant to binding are those that both map to a
replacement and scale to many concepts at once. The five methods we compare
against (\cref{sec:exp_setup}) meet both criteria, and they differ mainly in
how they edit the model.
\uce~\cite{gandikota2024unified} edits cross-attention projections in closed
form, aligning erased concepts with replacements or the empty prompt while
preserving other concepts. \mace~\cite{lu2024mace} also uses replacements,
such as super-categories or generic concepts, and supports up to 100
concepts. \speed~\cite{li2026speed} and \scapre~\cite{deng2026forget}
similarly apply replacements to many concepts in closed form.
\sculpt~\cite{li2025sculpting} instead \emph{fine-tunes} the model, with
each erased concept's superclass as its replacement. It trains only a sparse
subset of the cross-attention weights, which a dynamic mask chooses and
periodically refreshes by their gradients. We integrate this mask into the main
training setting of \method (\cref{sec:method_loss}).

Broadly speaking, erasure methods aim to \emph{remove} a concept, even when they
use a replacement to do so. Binding, in contrast, \emph{retains} the concept
$\concept$ and requires it to be generated with the target attribute $\tattr$,
which the erasure methods above are not designed to enforce.

In contrast to erasure, TIME~\cite{orgad2023editing} addresses a different
problem: it retains the concept and edits its \emph{implicit assumptions},
the attributes a model associates with the concept when the prompt does not
specify them. For example, such an edit can make ``a car'' yield a
\targetword{red} car.
Concept binding, however, is also defined to \emph{override} conflicting attributes that the
prompt states explicitly (\eg, ``a \conflictword{blue} car''), which TIME
does not discuss.
Nevertheless, for evaluation, we adopt TIME's CLIP~\cite{radford2021learning}
test, which classifies each generated image according to whether it better
matches the source or the destination prompt.

Attribute binding in compositional
generation~\cite{chefer2023attend,feng2023training,rassin2023linguistic} is a
different problem, unrelated to concept binding despite the similar name. It
asks a model to follow the attributes that a prompt states and to assign each
of them to the right object, so that ``a red car and a blue truck'' yields a
red car and a blue truck.

\section{Concept binding}
\label{sec:problem}

\begin{figure*}[t]
  \centering
  \tikzset{
    motxt/.style={font=\footnotesize,inner sep=1pt},
    motag/.style={font=\scriptsize,inner sep=0.5pt,text=black!55},
    mopill/.style={rounded corners=5pt,fill=white,draw=black!20,line width=0.4pt,inner xsep=4pt,inner ysep=2.5pt},
    moflow/.style={-{Stealth[length=5pt,width=4.5pt,round]},line width=0.9pt,line cap=round},
    moflowT/.style={moflow,fireInk!80},
    moflowO/.style={moflow,snowInk!75!black},
    moflowG/.style={moflow,black!45},
    moloss/.style={rounded corners=6pt,fill=white,draw=black!55,line width=0.7pt,font=\small,
      inner xsep=6pt,inner ysep=4pt},
  }%
  \pgfdeclarelayer{mocard}\pgfsetlayers{mocard,background,main}%
  \newcommand{\mopic}[3]{\node[minimum size=1.15cm,inner sep=0pt,rounded corners=3pt,
    path picture={\node at (path picture bounding box.center)
    {\includegraphics[width=1.15cm]{figures/method_overview/#3.png}};}] (#1) at #2 {};}%
  \newcommand{\moplaceholder}[3]{\node[minimum size=1.15cm,inner sep=1pt,rounded corners=3pt,
    fill=black!12,draw=black!35,dashed,font=\tiny,text=black!60,align=center,text width=1.05cm]
    (#1) at #2 {#3};}%
  \newcommand{\mosmall}[1]{{\tikzset{every node/.append style={anchor=center}}\scalebox{0.7}{\modelshape{#1}}}}%
  \newcommand{\mostem}[4]{%
    #2{img}{(0.75,1.0)}{#3}
    \node[motxt,below=1pt of img] {\mosmall{original}\ on #4};
    \node[motxt] (x) at (2.45,1.0) {#1};
    \draw[moflowG] (img.east)--node[motag,above=1pt]{+ noise} (x.west);
    \node[inner sep=0pt] (mt) at (4.0,1.5) {\modelshape{trained}};
    \node[inner sep=0pt] (mo) at (4.0,0.55) {\modelshape{original}};
    \draw[moflowT] (x.east) to[out=20,in=180] (mt.west);
    \draw[moflowO] (x.east) to[out=-20,in=180] (mo.west);}%
  \newcommand{\mohead}[4]{%
    \node[motxt,anchor=west] (et) at (4.45,1.5) {#1};
    \node[motxt,anchor=west] (eo) at (4.45,0.55) {#2};
    \node[moloss] (L) at (#4,1.0) {#3};
    \draw[moflowT] (et.east) to[out=0,in=150] (L.north west);
    \draw[moflowO] (eo.east) to[out=0,in=-150] (L.south west);}%
  \newcommand{\mocard}[2]{\begin{pgfonlayer}{mocard}
    \fill[black!5,rounded corners=5pt] (#1,-0.72) rectangle (#2,2.82);\end{pgfonlayer}}%
  \begin{tikzpicture}
    \mostem{$\xdst$}{\mopic}{red_car}{``a \targetword{red} car''}
    \node[motxt,anchor=base east] (s0) at (3.15,2.42) {$\psrc$: ``an};
    \node[motxt,anchor=base west] (s1) at (s0.base east) {\complword{old}};
    \node[motxt,anchor=base west] (s2) at ([xshift=0.5pt]s1.base east) {\conflictword{blue}};
    \node[motxt,anchor=base west] (s3) at ([xshift=0.5pt]s2.base east) {\synword{automobile}''};
    \node[motag,below=0pt of s1] (t1) {$\compl$};
    \node[motag,below=0pt of s2] (t2) {$\cattr$};
    \node[motag] (t3) at ([xshift=-2pt]s3.south |- t2) {$\cform$};
    \begin{pgfonlayer}{background}\node[mopill,fit=(s0)(s3)(t1)(t3)] (src) {};\end{pgfonlayer}
    \draw[moflowT] (src.south -| mt)--(mt.north);
    \node[motxt] (d) at (4.0,-0.3)
      {$\pdst$: ``an \complword{old} \targetword{red} \synword{automobile}'',\quad
       $\pneg = \cattr$: ``\conflictword{blue}''};
    \begin{pgfonlayer}{background}\node[mopill,fit=(d)] (dst) {};\end{pgfonlayer}
    \draw[moflowO] (dst.north -| mo)--(mo.south);
    \mohead{$\denoiser_\theta(\xdst, t, \psrc)$}{$\tilde\denoiser_{\theta_0}(\xdst, t, \pdst, \cattr)$}{$\lbind$}{7.9}
    \mocard{-0.4}{8.6}

    \begin{scope}[xshift=9.15cm]
    \mostem{$\xnoisy{p}$}{\mopic}{blue_truck}{$p$}
    \node[motxt] (pp) at (4.0,2.4) {$p \in \pset{nbr}$: ``a \conflictword{blue} truck''};
    \begin{pgfonlayer}{background}\node[mopill,fit=(pp)] (pq) {};\end{pgfonlayer}
    \draw[moflowT] (pq.south -| mt)--(mt.north);
    \node[motxt] (pex) at (4.0,-0.3) {$p$: ``a \conflictword{blue} truck''};
    \begin{pgfonlayer}{background}\node[mopill,fit=(pex)] (pexp) {};\end{pgfonlayer}
    \draw[moflowO] (pexp.north -| mo)--(mo.south);
    \node[motag,align=left,anchor=south west] at (-0.3,-0.62)
      {the same for every\\ $p \in \pset{nbr} \cup \pset{gen} \cup \pset{dst}$};
    \mohead{$\denoiser_\theta(\xnoisy{p}, t, p)$}{$\denoiser_{\theta_0}(\xnoisy{p}, t, p)$}{$\lpres$}{7.3}
    \mocard{-0.4}{7.9}
    \end{scope}
  \end{tikzpicture}
  \caption{\textbf{Training \method, for binding \ent{car} to \ent{\targetword{red}}.}
  Left: one source prompt states a complementary attribute, a conflicting attribute and a synonym, and the
  edited model \captrained\ learns to predict for it what the original model \caporiginal\ predicts for its
  destination prompt, guided away from the conflicting attribute. Right: on a preserved prompt, here a
  neighboring one, the edited model matches the original model.}
  \label{fig:method_overview}
\end{figure*}
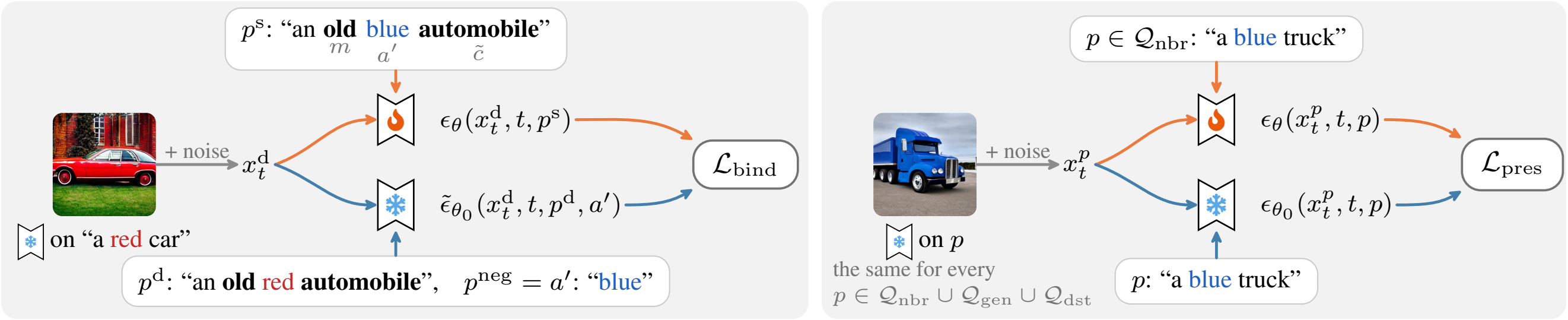

\subsection{Problem overview}
\label{sec:problem_overview}

In concept binding, an edited concept $\concept$ is to be bound to a target
attribute $\tattr$ through an edit of the weights of a pretrained text-to-image
model. In our running example (\cref{tab:objectives}), the edited concept is
\ent{car} and the target attribute is \ent{\targetword{red}}. As discussed in
the introduction, a meaningful binding should be tight, holding for every prompt
describing the edited concept. This includes indirect cases, such as prompts
that name it by a synonym, and more difficult cases, such as prompts that state
an attribute conflicting with the target attribute. A meaningful binding should
also be local, preserving the model's behavior for other concepts. We make these
aims concrete as two goals, binding and preservation, which we express through
six objectives, as discussed below.

\Cref{tab:objectives} lists the six objectives, with an example of each.
The binding goal comprises four objectives: applying the target attribute to
the edited concept in (i)~the bare prompt, (ii)~prompts with a conflicting
attribute, which the binding should override, (iii)~prompts with a
complementary attribute, which it should retain, and (iv)~prompts that refer
to the concept using a synonym. The preservation goal comprises two objectives:
retaining the model's behavior for (v)~neighboring concepts such as
\ent{truck} and (vi)~distant concepts such as \ent{shirt}, which keep any
attribute that a prompt states for them, so ``a \conflictword{blue} truck''
should still yield a \conflictword{blue} truck. We distinguish the preservation
objectives for neighboring and distant concepts for two reasons. First, our
method and the compared methods mostly rely on neighboring concepts in their
edits. Second, the relative importance of preserving each
group may vary across applications.

\subsection{Formal setting}
\label{sec:basic_problem_formal}

\paragraph{Domains.}
A binding belongs to a domain consisting of a category of concepts, such as
vehicles, and an attribute axis, such as colors, representing the possible
values of a property of those concepts. Other concepts in the category are
the neighboring concepts of the edited concept $\concept$, while concepts
outside the category, such as \ent{shirt}, are its distant concepts.
Similarly, other attributes on the axis are conflicting attributes, while
attributes outside the axis, such as \ent{old}, are complementary attributes.
The binding overrides a conflicting attribute $\cattr$ but preserves a
complementary one: ``an old \conflictword{blue} car'' should yield an old
\targetword{red} car.

The four domains of \benchname (\cref{sec:benchmark}) are vehicles with
colors, foods with art styles, animals with locations, and celebrities with
clothing items. We denote a domain by $\domain = (\category, \attraxis)$,
where $\category$ is its category and $\attraxis$ is its attribute axis. The
edited concept is $\concept \in \category$, the target attribute is
$\tattr \in \attraxis$, and a conflicting attribute is
$\cattr \in \attraxis \setminus \{\tattr\}$.
The neighboring concepts are those in $\category \setminus \{\concept\}$, and the
distant concepts are those outside $\category$.

\paragraph{Prompts.}
A prompt of the edited concept may state a conflicting attribute, as
``a \conflictword{blue} car'' does, or none, as ``a car'' does. Following
\citet{orgad2023editing} and \citet{gandikota2024unified}, we pair each source
prompt $(\concept, \cattr)$, which the edited model receives, with a
destination prompt $(\concept, \tattr)$, which describes the image that the
source prompt should yield. For ``a \conflictword{blue} car'', $\cattr$ is \conflictword{blue}, whereas
for ``a car'', $\cattr$ is empty. Both source prompts share the same destination
prompt, ``a \targetword{red} car''. The edit should leave other concepts unchanged, so
a prompt of another concept is its own destination prompt.
\paragraph{Synonyms and complementary attributes.}
A prompt may also refer to the edited concept by a synonym, such as
\ent{automobile} for \ent{car}, which inherits the binding, so
``a \conflictword{blue} automobile'' should yield a \targetword{red} automobile.
We call the edited concept and each of its synonyms a concept form $\cform$.
A prompt may also state a complementary attribute $\compl$, which the destination
prompt keeps. A source prompt is therefore $(\cform, \compl, \cattr)$ and its
destination prompt is $(\cform, \compl, \tattr)$, where $\compl$, like $\cattr$,
may be empty.
\paragraph{The binding and preservation goals.}
We denote by $\theta_0$ the parameters of the original model and by $\theta$
those of the edited model. The binding goal requires the edited model to
generate, from each source prompt $(\cform, \compl, \cattr)$, images similar to
those that the original model generates from the destination prompt
$(\cform, \compl, \tattr)$. Every concept other than $\concept$, neighboring or
distant, is a preserved concept.
The preservation goal requires the edited
model to generate, from each prompt of a preserved concept, images similar to
those that the original model generates from the same prompt.

\section{Method}
\label{sec:method}
Next, we present \method, which trains the edited model with a binding loss and a preservation loss (\cref{fig:method_overview}). We start with preliminaries (\cref{sec:prelims}), then define the losses (\cref{sec:method_loss}) and the training flow (\cref{sec:method_data}).

\subsection{Preliminaries}
\label{sec:prelims}

\paragraph{Text-conditioned latent diffusion models.}
Latent diffusion models~\cite{rombach2022high} generate images in the latent space of a
pretrained autoencoder. The diffusion process runs over $T$ timesteps. The noised latent $x_t$
at timestep $t \in \{0, \dots, T-1\}$ is a weighted sum of a clean
latent $x_0$ and Gaussian noise $\epsilon \sim \mathcal{N}(0, I)$, in which the weight of the noise
grows with $t$~\cite{ho2020denoising}. The denoising network $\denoiser_\theta(x_t, t, p)$, conditioned
on a text prompt $p$, is trained to predict this noise by minimizing
$\mathbb{E}_{x_0, p, \epsilon, t} \| \epsilon - \denoiser_\theta(x_t, t, p) \|_2^2$.

\paragraph{Classifier-free guidance.}
Diffusion models are commonly sampled with classifier-free guidance~\cite{ho2021classifierfree,nichol2022glide}, which
combines the noise predicted given a prompt $p$ with the noise predicted given the empty prompt
$\pempty$, both on the same $x_t$ and $t$, which we omit here for brevity,
\begin{equation}
  \tilde\denoiser_\theta(p) = \denoiser_\theta(\pempty)
  + w \big( \denoiser_\theta(p) - \denoiser_\theta(\pempty) \big),
\end{equation}
where $w$ is the guidance scale. A negative prompt
$\pneg$~\cite{ban2024understanding} specifies what to avoid and replaces
$\pempty$ in the guidance formula:
\begin{equation}
  \tilde\denoiser_\theta(p, \pneg) = \denoiser_\theta(\pneg)
  + w \big( \denoiser_\theta(p) - \denoiser_\theta(\pneg) \big).
  \label{eq:guidance}
\end{equation}
\paragraph{Cross-attention.}
In U-Net diffusion models, the prompt enters $\denoiser_\theta$ through
cross-attention layers~\cite{rombach2022high}. The features of $x_t$ form the queries, and
the token embeddings of $p$ are projected to keys and values, so each token steers the image
regions that attend to it~\cite{rombach2022high,hertz2023prompt}. Many editing methods therefore modify only these layers~\cite{orgad2023editing,gandikota2024unified,lu2024mace}. In diffusion
transformers~\cite{esser2024scaling}, joint text-image attention layers play the same role.

\subsection{Binding and preservation losses}
\label{sec:method_loss}

\paragraph{Binding loss.}
Following prior erasure methods~\cite{gandikota2023erasing,lyu2024one}, we train the edited model so that its prediction for a source prompt matches the original
model's prediction for the corresponding destination prompt (\cref{fig:method_overview}, left). Let $\psrc$ be a source prompt and $\pdst$ its destination
prompt. We call $(\psrc, \pdst)$ a binding pair. The set of binding pairs
used for training, denoted by $\pairset$, is built before training
(\cref{sec:method_data}). We use $\theta$ to denote the parameters of the edited model and $\theta_0$
to denote those of the original model. First, the original model generates an image
from the bare destination prompt, here ``a \targetword{red} car''. We then add noise to the
image's latent representation at timestep $t$, obtaining $\xdst$. To construct the prediction that the edited model will learn to match, we
evaluate the original model twice on $\xdst$ at timestep $t$: once conditioned
on the destination prompt $\pdst$, and once conditioned on the conflicting
attribute $\cattr$ of the source prompt. In our running example, the source prompt is
``a \conflictword{blue} car'' and the destination prompt is ``a \targetword{red} car'', so the conflicting
attribute is ``\conflictword{blue}''.

We combine these two noise predictions using classifier-free guidance
(\cref{eq:guidance}), with $\pdst$ as the prompt and $\cattr$ as the negative
prompt. The guidance scale $w$ controls the strength of the shift toward the
destination prompt and away from the conflicting attribute. We denote the
resulting guided prediction by
$\tilde\denoiser_{\theta_0}(\xdst, t, \pdst, \cattr)$:
\begin{equation}
  \begin{split}
    &\tilde\denoiser_{\theta_0}(\xdst, t, \pdst, \cattr) = {} \\
    &\quad \denoiser_{\theta_0}(\xdst, t, \cattr)
    + w \big( \denoiser_{\theta_0}(\xdst, t, \pdst)
    - \denoiser_{\theta_0}(\xdst, t, \cattr) \big).
  \end{split}
  \label{eq:binding_target}
\end{equation}
When the source prompt has no conflicting attribute
\mbox{($\cattr = \noattr$)},
we set $w = 1$. The guidance terms then cancel, leaving only the original
model's prediction conditioned on the destination prompt:
\begin{equation}
  \tilde\denoiser_{\theta_0}(\xdst, t, \pdst, \noattr)
  = \denoiser_{\theta_0}(\xdst, t, \pdst).
\end{equation}
All predictions used in the loss
are computed from the same noised latent $\xdst$ and timestep $t$. The binding
loss minimizes the squared distance between the edited model's prediction conditioned on the source prompt $\psrc$ and the original model's prediction
on the destination prompt $\pdst$ using negative guidance:
\begin{equation}
  \lbind(\psrc, \pdst) =
  \big\| \tilde\denoiser_{\theta_0}(\xdst, t, \pdst, \cattr)
  - \denoiser_\theta(\xdst, t, \psrc) \big\|_2^2 .
  \label{eq:binding_loss}
\end{equation}

\paragraph{Preservation loss.}
We denote by $p$ a prompt we want to preserve. The preservation loss is the standard diffusion
training loss (\cref{sec:prelims}) on $p$, with the original model's prediction as the target
(\cref{fig:method_overview}, right):
\begin{equation}
  \lpres(p) = \big\| \denoiser_{\theta_0}(\xnoisy{p}, t, p) - \denoiser_\theta(\xnoisy{p}, t, p)
  \big\|_2^2 .
  \label{eq:preservation_loss}
\end{equation}
Here, $\xnoisy{p}$ is an image that the original model generates for $p$, noised to $t$.
To preserve the original model's behavior on $p$, we train the edited model
to match the original model's noise prediction, rather than improve its prediction of the added noise $\epsilon$. We apply this preservation loss
to three prompt sets, each protecting a different part of the model:
(i)~$\pset{nbr}$ holds prompts of neighboring concepts, including those with the target
attribute. These are the most exposed to leakage.
(ii)~$\pset{gen}$ holds general prompts such as ``a photo of''. It guards against drift of the
whole model.
(iii)~$\pset{dst}$ holds only the bare destination prompt. It keeps how the original model renders
the target attribute on the edited concept.

\paragraph{Full training objective.}
Putting the two losses together, the edited model minimizes
\begin{equation}
  \mathcal{L} = \lbind(\pairset) + \sum_{k \in \psetkinds}
  \lambda_k \, \lpres(\pseti),
  \label{eq:total_loss}
\end{equation}
where $\lbind(\pairset)$ averages $\lbind(\psrc, \pdst)$ over $\pairset$, the set of all binding
pairs, and $\lpres(\pseti)$ averages $\lpres(p)$ over all the prompts of the preservation set
$\pseti$. The exact weights $\lambda_k$ and the guidance
scale $w$ of \cref{eq:binding_target} are given in \appref{sec:supp_hyperparams}.

\paragraph{Timesteps.}
We train only at high noise levels, sampling $t$ uniformly from
$\{\tmin, \dots, T-1\}$ (see \appref{sec:supp_hyperparams} for $\tmin$). At low noise levels,
the target attribute is already visible in $\xdst$. This can conflict with
the attribute specified by the source prompt, making learning more difficult.

\paragraph{Trained weights.}
\method fine-tunes a sparse subset of cross-attention weights, selected and periodically
refreshed using the gradient-based strategy of Sculpting Memory~\cite{li2025sculpting}.
On larger models, it instead trains a LoRA update~\cite{hu2022lora}, which needs less GPU memory (see Appendices~\ref{sec:supp_mask} and~\ref{sec:supp_large_models} for details of both).

\subsection{Training flow}
\label{sec:method_data}
Before training, we construct the binding pairs $\pairset$ and the
preservation prompt sets $\pseti$ from the entities provided to \method.
We also use the original model to generate a separate, fixed
pool of images for each preservation prompt and for the bare destination
prompt (Appendices~\ref{sec:supp_prompt_world} and~\ref{sec:supp_training_data} detail the prompts, their sampling and pool sizes).

At each training step, we sample a binding pair from $\pairset$ and an
image from the pool for the bare destination prompt. We also sample one
prompt $p$ from each preservation set $\pseti$ and an image from its
corresponding pool.

For each example, we sample a timestep $t$ and add noise to all sampled
images at that timestep. We use the noised latent $\xdst$ of the
destination image to compute the binding loss. For each preservation
prompt $p$, we use its image's noised latent $\xnoisy{p}$ to compute the
preservation loss.

\section{The \benchname benchmark}
\label{sec:benchmark}
Since concept binding is a new problem, no existing benchmark evaluates it.
We therefore carefully curated \benchname, the first benchmark for concept binding,
which consists of 348 tasks. Each task binds a concept to an attribute by editing a fresh copy of the
original model $\theta_0$.
Although each task holds a single binding, it still requires many mappings,
one from every source prompt of the edited concept to its destination prompt.
The benchmark is therefore relevant only to methods that fit many mappings in one model,
such as those designed to erase many concepts at once~\cite{lu2024mace,li2026speed,deng2026forget,li2025sculpting}.

\subsection{Domains and partitions}
\label{sec:benchmark_domains}

\paragraph{Domains.}
The benchmark covers four domains: vehicles with colors (\eg, \ent{truck} $\to$
\ent{yellow}), foods with art styles (\ent{pizza} $\to$ \ent{Chesley Bonestell style}),
animals with locations (\ent{horse} $\to$ \ent{in a park}), and celebrities with
clothing items (\ent{Reese Witherspoon} $\to$ \ent{flannel shirt}). Each domain changes
the image differently. Color changes the concept's color while preserving its
shape and texture. Art style changes the rendering of the entire image, from
the palette to fine details such as brushwork. Location changes the surrounding
scene and its lighting. Clothing changes
part of the concept's appearance, often subtly affecting its shape and texture. 

To avoid tailoring the benchmark to our method, we take the concepts and attributes from previously published lists wherever possible.
The vehicles, foods and animals are MS-COCO categories~\cite{lin2014microsoft}, and the colors are the 11 distinct colors that \citet{berlin1969basic} identified as basic colors shared across languages.
The celebrities and art styles come from the erasure sets of MACE~\cite{lu2024mace}.
From these, we retain only celebrities and art styles that the original model can generate in every combination within their respective domains.
We compiled our own lists of locations and clothing items, since no published list suited \sdOneFour (see \appref{sec:supp_domains}).

\paragraph{Full and main benchmarks.}
The full benchmark holds every binding of every domain, $|\category| \cdot |\attraxis|$ tasks
per domain and 348 in total. Since every task needs its own edited model, evaluating each method
on all of them is too costly, so we sample from it a smaller main benchmark of 64 tasks,
16 per domain, on which all methods are compared.
The tasks of each domain are sampled with a fixed seed to cover a diverse set of
concepts and attributes. A disjoint
validation set of 16 tasks, 4 per domain, is sampled the same way and serves for tuning. All three sets
are fixed. \appref{sec:supp_partitions} describes the sampling.

\subsection{Tasks and evaluation}
\label{sec:benchmark_tasks}
Each task also includes the entities of its binding, which are the synonyms of the edited concept,
its conflicting and complementary attributes, and its neighboring and distant concepts,
all drawn from its domain.
The synonyms, attributes, and neighboring concepts are split into seen elements,
which are given to the methods, and unseen elements, which are used only for
evaluation to test whether the binding generalizes to them. Distant concepts are not split,
since no method is given them, and are used only for evaluation.
The benchmark also fixes the evaluation prompts of each task, which cover all six objectives,
and the number of images generated from each prompt.
\Cref{sec:exp_metrics} defines the metrics computed on these images, and Appendices~\ref{sec:supp_split} and~\ref{sec:supp_eval_prompts} detail the seen/unseen split and the evaluation prompts.

\section{Experiments}
\label{sec:experiments}
\begin{figure*}[t]
  \centering
  \newcommand{\cmvyscale}{0.7}%
  \tikzset{
    cmvtxt/.style={inner sep=0pt,font=\tiny\sffamily},
    cmvhead/.style={inner sep=0pt,font=\fontsize{5.8}{7}\selectfont\sffamily\bfseries},
    cmvto/.style={-{Stealth[length=5pt,width=4.5pt]},line width=1pt,black!55},
    cmvline/.style={line width=1pt,black!55},
    cmvmade/.style={-{Stealth[length=4.5pt,width=4pt]},black,line width=0.8pt},
    cmvtick/.style={black,line width=0.7pt},
    cmvdiff/.style={fill=targetInk!80,draw=targetInk!55!black,line width=0.8pt},
    cmvdash/.style={dash pattern=on 2.5pt off 1.8pt,black!55,line width=0.5pt},
  }%
  \newcommand{\cmvpic}[4]{\node[minimum size=#3,inner sep=0pt,rounded corners=2.5pt,
    path picture={\node at (path picture bounding box.center)
    {\includegraphics[width=#3]{figures/clip_metrics/#4.png}};}] (#1) at #2 {};}%
  \newcommand{\cmvrow}[4]{%
    \begin{scope}[shift={(0.4,#1)}]
    \node[cmvtxt,anchor=east] at (1.15,0) {#2};
    \draw[cmvmade] (1.21,0)--(1.47,0);
    \node[inner sep=0pt] at (1.7,0) {\modelshape{#3}};
    \draw[cmvmade] (1.93,0)--(2.34,0);
    \cmvpic{r#4}{(2.8,0)}{0.85cm}{#4}
    \end{scope}}%
  \newcommand{\cmvcard}[1]{%
    \begin{scope}[on background layer]
    \path let \p1=(current bounding box.west), \p2=(current bounding box.east) in
      [fill=black!5,rounded corners=4pt] (\x1-0.3cm,-0.72) rectangle (\x2+0.3cm,4.1)
      node[anchor=north west,inner sep=0pt,font=\scriptsize\sffamily] at (\x1-0.15cm,3.98)
      {\panelmark{fig:clip_metrics}{#1}};
    \end{scope}}%
  \pgfmathsetmacro{\cmvFu}{1.7+3.4*1.7/3.8}%
  \pgfmathsetmacro{\cmvFl}{-0.22}%
  \pgfmathsetmacro{\cmvrel}{\cmvFl+(\cmvFu-\cmvFl)*\numOursBindRel/100}%
  \resizebox{\linewidth}{!}{%
  \begin{tikzpicture}[baseline=(t.north),yscale=\cmvyscale]
    \node[cmvhead] (t) at (3.3,3.85) {\Relclip};
    \shade[bottom color=conflictInk!80,top color=targetInk!80,rounded corners=2pt]
      (4.3,-0.4) rectangle (4.68,3.4);
    \foreach \y in {\cmvFl,\cmvrel,\cmvFu} \draw[cmvtick] (4.3,\y)--(4.68,\y);
    \node[cmvtxt,anchor=west] at (4.76,\cmvFu) {100\%};
    \node[cmvtxt,anchor=west] at (4.76,\cmvFl) {0\%};
    \node[cmvtxt,anchor=west,align=left] at (4.78,1.5) {CLIP similarity\\to \exdst};
    \cmvrow{3}{\exdst}{original}{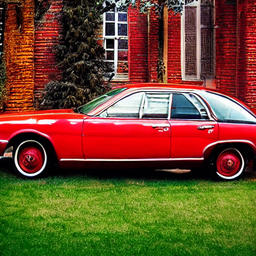}
    \cmvrow{1.5}{\exsrc}{trained}{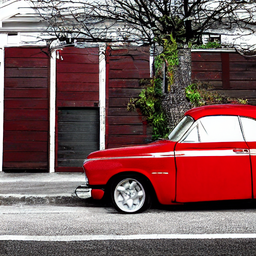}
    \cmvrow{0}{\exsrc}{original}{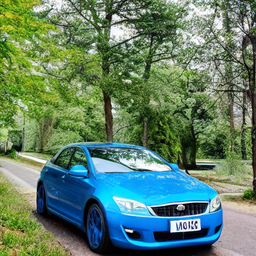}
    \draw[cmvto] (3.645,\cmvFu)--(4.27,\cmvFu);
    \draw[cmvto] (3.645,1.7)-|(3.92,\cmvrel)--(4.27,\cmvrel);
    \draw[cmvto] (3.645,\cmvFl)--(4.27,\cmvFl);
    \cmvcard{a}
  \end{tikzpicture}\hspace{0.9em}%
  \begin{tikzpicture}[baseline=(t.north),yscale=\cmvyscale]
    \node[cmvhead] (t) at (3.9,3.85) {\Clipmargin};
    \newcommand{\cmvgap}[2]{\tikz[baseline=-0.6ex]\draw[cmvdiff] (0,{-0.11*\cmvyscale}) rectangle ({#1-#2},{0.11*\cmvyscale});}%
    \newcommand{\cmvpair}[4]{%
      \draw[cmvto] (3.645,#1+0.15)--(4.3,#1+0.15);
      \node[cmvtxt,anchor=south,text=black!70] at (3.97,#1+0.26) {CLIP};
      \fill[targetInk!25] (4.6,#1+0.18) rectangle (4.6+#2,#1+0.42);
      \fill[conflictInk!30] (4.6,#1-0.12) rectangle (4.6+#3,#1+0.12);
      \node[cmvtxt,anchor=west] at (4.65,#1+0.3) {\exdst};
      \node[cmvtxt,anchor=west] at (4.65,#1) {\exsrc};
      \node[inner sep=0pt,font=\normalsize] at (4.45,#1) {$-$};
      \draw[black,line width=0.6pt] (4.35,#1-0.19)--(4.6+#2+0.08,#1-0.19);
      \draw[cmvdash] (4.6+#3,#1+0.42)--(4.6+#3,#1-0.48);
      \draw[cmvdash] (4.6+#2,#1+0.18)--(4.6+#2,#1-0.26);
      \draw[cmvdiff] (4.6+#3,#1-0.48) rectangle (4.6+#2,#1-0.26);
      \node[cmvtxt,anchor=east] at (4.52+#3,#1-0.37) {difference};
      \node[inner sep=0pt,anchor=west] at (4.68+#2,#1-0.37) {#4};}%
    \cmvrow{3}{\exdst}{original}{upper}
    \cmvrow{1.5}{\exsrc}{trained}{edited}
    \cmvpair{3}{3.0}{1.6}{\iconoriginal}
    \cmvpair{1.5}{2.7}{1.86}{\icontrained}
    \node[cmvtxt] at (3.9,0.0) {\Clipmargin{} $=$
      \raisebox{-0.3ex}{$\dfrac{\icontrained\;\cmvgap{2.7}{1.86}}{\iconoriginal\;\cmvgap{3.0}{1.6}}$}};
    \node[cmvtxt,anchor=east,align=left] at (8.05,0.0) {\scalebox{0.7}{\normalsize\modelshape{original}}~original model\\[1pt]
      \scalebox{0.7}{\normalsize\modelshape{trained}}~edited model};
    \cmvcard{b}
  \end{tikzpicture}}
  \caption{\textbf{The two CLIP scores.}
  (a)~The share of the gap between the original model's images (\caporiginal) that the edited
  model's image (\captrained) closes (\cref{eq:relclip}).
  (b)~The edited image's margin between the two prompts, relative to the original model's image
  of \exdst{} (\cref{eq:clipmargin}).}
  \label{fig:clip_metrics}
\end{figure*}
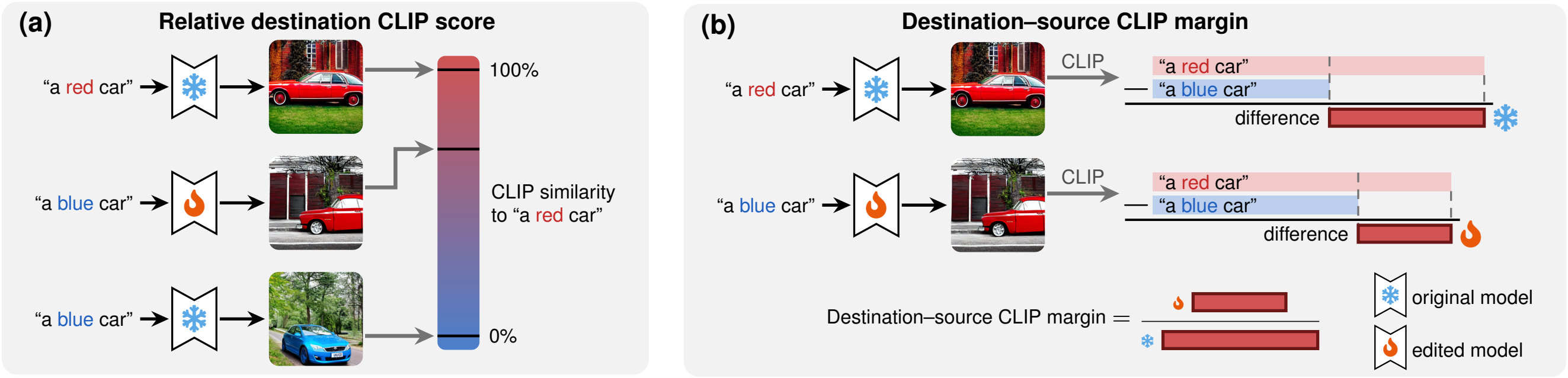

\subsection{Setup}
\label{sec:exp_setup}
We evaluate all methods on \sdOneFour~\cite{rombach2022high}, using the 64 tasks of the main
benchmark. \method uses a single configuration for all tasks,
without domain-specific tuning, and hence its results in all four domains demonstrate that it is
effective across diverse settings. We compare it with \uce~\cite{gandikota2024unified},
\mace~\cite{lu2024mace}, \speed~\cite{li2026speed}, \scapre~\cite{deng2026forget} and
\sculpt~\cite{li2025sculpting}, erasure methods that map the erased concept to a replacement
concept and scale to many concepts at once.
Every method receives the same training prompts as \method. Each compared method follows the
recipes its authors published, which sometimes offer several options, and uses as many of the training prompts as its design allows.
Since none of these methods targets binding, it is unclear which of
their settings suits it best, so we report three versions of each, and the version named after
the method is the main one (see \appref{sec:supp_competitors}). All methods generate their evaluation
images with the same sampler and the same random seeds. We also evaluate \method with LoRA (\cref{sec:method_loss}).
\label{sec:exp_metrics}
\begin{figure*}[t]
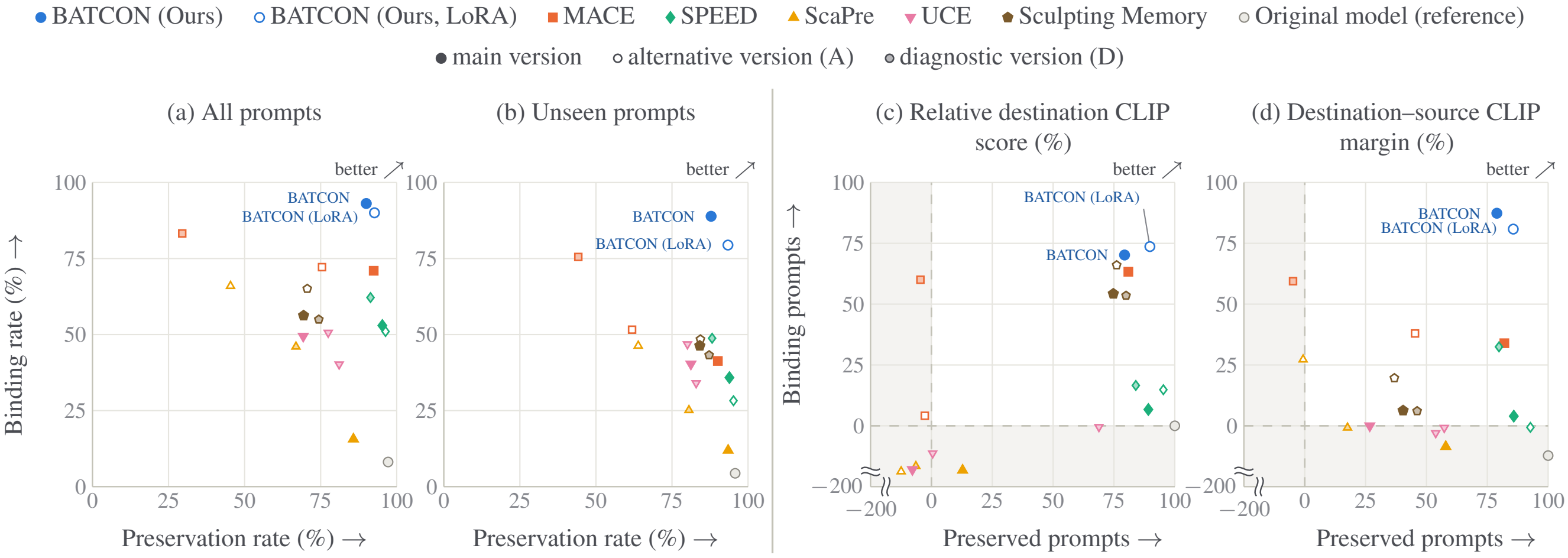

  \centering
  \tikzset{
    negative side/.style={fill=chartGrid!45},
    zero line/.style={draw=chartAxis, line width=0.5pt, dashed},
    part rule/.style={draw=chartAxis, line width=0.6pt},
    break line/.style={draw=chartInk, line width=0.45pt},
    scale break/.pic={
      \fill[white] (-0.85pt,-3pt) .. controls (-2.45pt,-1pt) and (0.75pt,1pt) .. (-0.85pt,3pt)
        -- (0.85pt,3pt) .. controls (2.45pt,1pt) and (-0.75pt,-1pt) .. (0.85pt,-3pt) -- cycle;
      \draw[break line] (-0.85pt,-3pt) .. controls (-2.45pt,-1pt) and (0.75pt,1pt) .. (-0.85pt,3pt);
      \draw[break line] (0.85pt,-3pt) .. controls (-0.75pt,-1pt) and (2.45pt,1pt) .. (0.85pt,3pt);
    },
    axis title/.style={font=\footnotesize, text=chartInk, inner sep=0pt, text height=6pt, text depth=2pt},
    better sign/.style={font=\fontsize{6}{7}\selectfont, text=chartInk, inner sep=0pt,
      anchor=south east},
  }
  \pgfplotsset{
    metric scatter/.style={
      scale only axis,
      grid=major, major grid style={draw=chartGrid, line width=0.4pt},
      axis x line*=bottom, axis y line*=left, axis line style={draw=chartAxis},
      tick style={draw=none}, ticklabel style={font=\scriptsize, text=chartMuted},
      xticklabel style={yshift=1.5pt}, yticklabel style={xshift=1.5pt},
      label style={font=\footnotesize, text=chartInk}, ylabel shift=-5pt, xlabel shift=-2pt,
      title style={font=\footnotesize, text=chartInk, yshift=-2pt},
      clip=false, scaled ticks=false,
    },
    row legend/.style={
      hide axis, scale only axis, width=1pt, height=1pt, xmin=0, xmax=1, ymin=0, ymax=1,
      legend columns=-1, legend cell align=left,
      legend style={at={(0.5,0)}, anchor=south, draw=none, fill=none,
        font=\footnotesize, text=chartInk,
        /tikz/every even column/.append style={column sep=8pt}},
    },
  }
  \def\ytitlegap{2.33pt}%
  \def\xtitlegap{-0.67pt}%
  \input{figures/metric_scatters/metric_scatters_axes}
  \begin{tikzpicture}
    \begin{axis}[
      metric scatter, metric scatters all, name=all,
      title={\parbox[b][2\baselineskip][t]{0.17\linewidth}{\centering\hyphenpenalty=10000\strut (a) All prompts}},
    ]
      \input{figures/metric_scatters/metric_scatters_all_points}
      \coordinate (all-lo) at (axis cs:0,0);
      \coordinate (all-hi) at (axis cs:100,100);
    \end{axis}
    \begin{axis}[
      metric scatter, metric scatters unseen, name=unseen,
      at={($(all.north east)+(15pt,0)$)}, anchor=north west,
      title={\parbox[b][2\baselineskip][t]{0.17\linewidth}{\centering\hyphenpenalty=10000\strut (b) Unseen prompts}},
    ]
      \input{figures/metric_scatters/metric_scatters_unseen_points}
      \coordinate (unseen-lo) at (axis cs:0,0);
      \coordinate (unseen-hi) at (axis cs:100,100);
    \end{axis}
    \begin{axis}[
      metric scatter, metric scatters rel, name=rel,
      at={($(unseen.north east)+(39pt,0)$)}, anchor=north west,
      title={\parbox[b][2\baselineskip][t]{0.2\linewidth}{\centering\hyphenpenalty=10000\strut (c) \Relclip (\%)}},
    ]
      \input{figures/metric_scatters/metric_scatters_rel_points}
      \coordinate (rel-lo) at (axis cs:0,0);
      \coordinate (rel-hi) at (axis cs:100,100);
    \end{axis}
    \begin{axis}[
      metric scatter, metric scatters diff, name=diff,
      at={($(rel.north east)+(22pt,0)$)}, anchor=north west,
      title={\parbox[b][2\baselineskip][t]{0.185\linewidth}{\centering\hyphenpenalty=10000\strut (d) \Clipmargin (\%)}},
    ]
      \input{figures/metric_scatters/metric_scatters_diff_points}
      \coordinate (diff-lo) at (axis cs:0,0);
      \coordinate (diff-hi) at (axis cs:100,100);
    \end{axis}
    \path let \p1 = (rel.outer west), \p2 = (rel.west) in coordinate (y title offset) at (\x1-\x2+\ytitlegap, 0);
    \path let \p1 = (rel.outer south) in coordinate (x title line) at (0, \y1-\xtitlegap);
    \coordinate (all-ytitle x) at ($(all.west) + (y title offset)$);
    \coordinate (rel-ytitle x) at ($(rel.west) + (y title offset)$);
    \foreach \panel/\xtitle in {all/\Presrate (\%) $\rightarrow$, unseen/\Presrate (\%) $\rightarrow$,
        rel/Preserved prompts $\rightarrow$, diff/Preserved prompts $\rightarrow$} {
      \coordinate (\panel-mid) at ($(\panel-lo)!0.5!(\panel-hi)$);
      \node[axis title, anchor=north] (\panel-xtitle) at (\panel-mid |- x title line) {\xtitle};
    }
    \node[axis title, rotate=90, anchor=south] (all-ytitle)
      at (all-ytitle x |- all-mid) {\Bindingrate (\%) $\rightarrow$};
    \node[axis title, rotate=90, anchor=south] (rel-ytitle)
      at (rel-ytitle x |- rel-mid) {Binding prompts $\rightarrow$};
    \foreach \panel in {all, unseen, rel, diff} {
      \node[better sign] at ($(\panel.north east)+(3pt,1pt)$) {better $\nearrow$};
    }
    \coordinate (panel gap) at ($($(unseen.east)+(5.25pt,0)$)!0.5!(rel-ytitle.north)$);
    \coordinate (ink right) at ($(diff.east)+(5.25pt,0)$);
    \coordinate (ink left) at (all-ytitle.north);
    \draw[part rule] (panel gap |- rel.outer north) -- (panel gap |- rel-xtitle.south);
    \coordinate (middle) at ($(ink left)!0.5!(ink right)$);
    \begin{axis}[row legend, at={($(middle |- rel.outer north)+(0,2pt)$)}, anchor=south]
      \addlegendimage{family=chartInk, mark=*, version main}\addlegendentry{main version}
      \addlegendimage{family=chartInk, mark=*, version alt, small version}
        \addlegendentry{alternative version (A)}
      \addlegendimage{family=chartInk, mark=*, version diag, small version}
        \addlegendentry{diagnostic version (D)}
    \end{axis}
    \begin{axis}[row legend, at={($(middle |- rel.outer north)+(0,15pt)$)}, anchor=south]
      \addlegendimage{family ours, version main}\addlegendentry{\methodours}
      \addlegendimage{family ours, version alt}\addlegendentry{\methodoursLoRA}
      \addlegendimage{family mace, version main}\addlegendentry{\mace}
      \addlegendimage{family speed, version main}\addlegendentry{\speed}
      \addlegendimage{family scapre, version main}\addlegendentry{\scapre}
      \addlegendimage{family uce, version main}\addlegendentry{\uce}
      \addlegendimage{family sculpt, version main}\addlegendentry{\sculpt}
      \addlegendimage{family baseline}\addlegendentry{\baseline (reference)}
    \end{axis}
    \coordinate (box top) at (current bounding box.north);
    \coordinate (box bottom) at (current bounding box.south);
    \pgfresetboundingbox
    \path[use as bounding box] (ink left |- box bottom) rectangle (ink right |- box top);
  \end{tikzpicture}
  \caption{\textbf{Binding vs.\ preservation} (\sdOneFour, 64 tasks).
  (a,\,b)~\Bindingrate vs.\ \presrate, on all prompts and on unseen prompts.
  (c,\,d)~CLIP scores of the images in (a).
  Each point is one method version, averaged over tasks; only \method's two points are named, and
  the legend tells the others apart.
  Shaded bands hold negative values at a compressed scale. All values are in \appref{sec:supp_results}.}
  \label{fig:metric_scatters}
\end{figure*}
\begin{description}[nosep, leftmargin=0pt]
\item[\Bindingrate and \presrate.] As in TIME~\cite{orgad2023editing}, we test each generated
image with CLIP~\cite{radford2021learning}, which compares its similarity to the desired prompt,
the prompt the image should match, with its similarity to an alternative prompt. The image wins
if it is more similar to the desired prompt. For binding, the desired prompt is the destination
prompt and the alternative prompt is the source prompt. For preservation, the desired prompt is
the preservation prompt itself, and the alternative prompt is the same prompt with its attribute
set to the target attribute. For example, when binding \ent{car} to \ent{\targetword{red}}, an
image generated from ``a \conflictword{blue} truck'' wins if it is more similar to
``a \conflictword{blue} truck'' than to ``a \targetword{red} truck''. For each prompt, we measure
the percentage of its images that win. The \bindingrate averages these percentages over the
prompts of each binding objective and then over the four binding objectives, and the \presrate
does the same over the two preservation objectives.
\item[\Relclip.] Winning the CLIP test alone does not guarantee that an image depicts the desired content: a blurred or out-of-domain image may match neither prompt but still be more similar to the desired one. We therefore introduce a score that measures how well the image matches the desired prompt, relative to reference images generated by the original model.

We denote by $\gen_\theta(p)$ an image that a model $\theta$
generates from a prompt $p$, and by $\CLIP(x, p)$ the CLIP similarity~\cite{hessel2021clipscore}
of an image $x$ to $p$. For each score, the edited-model image and reference images are all generated from the same initial noise.
Let $\psrc$ be a source prompt and $\pdst$ its destination prompt.
We score the edited model's image $\gen_\theta(\psrc)$ against two reference images generated by the original model $\theta_0$.
The lower reference, $\gen_{\theta_0}(\psrc)$, is generated from the source prompt, and the upper reference, $\gen_{\theta_0}(\pdst)$, from the destination prompt.
The score places the CLIP similarity of the edited model's image to $\pdst$ on a scale that runs
from the lower reference (0\%) to the upper reference (100\%)
(\panelref{fig:clip_metrics}{a}),
\begin{equation}
  \frac{\CLIP(\gen_\theta(\psrc), \pdst) - \CLIP(\gen_{\theta_0}(\psrc), \pdst)}
       {\CLIP(\gen_{\theta_0}(\pdst), \pdst) - \CLIP(\gen_{\theta_0}(\psrc), \pdst)}.
  \label{eq:relclip}
\end{equation}
A negative score means that the image matches $\pdst$ even less than the lower reference. For preservation, we use the desired and alternative prompts defined above.
The edited model's image and the upper reference are therefore generated from the desired prompt, and the lower reference from the alternative.
\item[\Clipmargin.] A win in the CLIP test can be marginal: CLIP may only slightly prefer the desired prompt. To distinguish such cases, we introduce another metric that measures how clearly the desired prompt wins.
We define the CLIP margin as the image's CLIP similarity to the desired prompt minus its CLIP similarity to the alternative.
Let $\gen_\theta(\psrc)$ be the edited model's image generated from the source prompt $\psrc$; we want it to be similar to the destination prompt $\pdst$. Let $\gen_{\theta_0}(\pdst)$ be the original model's image generated from $\pdst$.
The metric divides the CLIP margin of the image from the edited model by the margin of the image from the original model
(\panelref{fig:clip_metrics}{b}):
\begin{equation}
  \frac{\CLIP(\gen_\theta(\psrc), \pdst) - \CLIP(\gen_\theta(\psrc), \psrc)}
       {\CLIP(\gen_{\theta_0}(\pdst), \pdst) - \CLIP(\gen_{\theta_0}(\pdst), \psrc)}.
  \label{eq:clipmargin}
\end{equation}
A score of 100\% means that the image prefers the destination prompt $\pdst$ as clearly as the upper reference provided by the original model does, 0\% is a tie, and a negative score means that the image is more similar to $\psrc$.

For preservation, we again use the desired and alternative prompts as they were defined above.
The edited model and the original model each generate an image from the desired prompt in which we want to preserve, with the margin of the image from the original model serving as the reference. Both the \relclip and the \clipmargin are computed per image and then averaged
(see \appref{sec:supp_objectives} for details).

 \item[\qalign.] We use Q-Align~\cite{wu2023qalign}, an image quality metric, to rate each generated image on a scale from 1 to 5.
\end{description}

\subsection{Main results}
\label{sec:exp_main}
\begin{table}[t]
  \centering
  \caption{\textbf{Image quality.} For each competitor, we report the version with
  the highest \qalign; results for all versions are in \appref{sec:supp_results}. Values are means
  $\pm$ SE over tasks. The best non-reference value is bold. SM denotes
  \sculpt~\cite{li2025sculpting}.}
  \label{tab:quality}
  \footnotesize
  \setlength{\tabcolsep}{2.0pt}
\begin{tabular}{>{\columncolor{refrowgray}}ccccccc}
  \toprule
  \multicolumn{7}{c}{\qalign $\uparrow$} \\
  \cmidrule(lr){1-7}
  \baselineheader & \uceDtwo & \mace & \speedA & \scapre & \sculptshort\versiontag{A} & \methodours \\
  \midrule
  \pmsestack{3.730}{0.032} & \pmsestack{3.502}{0.037} & \pmsestack{\best{3.701}}{0.034} & \pmsestack{3.637}{0.027} & \pmsestack{3.243}{0.035} & \pmsestack{3.342}{0.033} & \pmsestack{3.669}{0.035} \\
  \bottomrule
\end{tabular}

\end{table}

\method is the only method that achieves both high
binding and preservation rates: \numOursBind\% and \numOursPres\%,
respectively (\cref{fig:metric_scatters}a). All other methods fall short on binding, preservation, or both. Some bind
the edited concept fairly effectively but distort other concepts: \maceD reaches a \bindingrate of
\numMaceOrigBind\%, but a \presrate of only \numMaceOrigPres\%.
Others preserve concepts about as well as \method but are less effective
at binding; \mace and every \speed version reach a \bindingrate of at most
\numMaceBind\%. Every \uce and \sculpt version falls short on both rates.
Even the \sculpt version that binds best, \sculptA, reaches \numSculptABind\%
\bindingrate and \numSculptAPres\% \presrate.

On unseen prompts (\cref{fig:metric_scatters}b), which test
whether the binding generalizes beyond the elements a method
is given, \method still reaches a \bindingrate of
\numOursUnseen\%, close to its \numOursBind\% on all prompts,
with a \presrate of \numOursUnseenPres\%. The compared methods
generalize far less. The \bindingrate of \mace
drops from \numMaceBind\% to \numMaceUnseen\%, and every
compared version that preserves at least as
well as \method binds fewer than half of the unseen prompts.
With LoRA, \method binds more prompts than any competitor (\numLoraBind\%) and preserves as well, but drops to \numLoraUnseen\% on unseen ones.

CLIP scores on the same images provide further evidence that \method
matches the destination prompts. On binding prompts, \method achieves a \relclip of \numOursBindRel\%,
higher than every compared method (\cref{fig:metric_scatters}c). In contrast, \uce and
\scapre have a negative \relclip: their edits move images further from
the destination prompt than the lower reference. \method also has by far
the highest \clipmargin, at \numOursBindMargin\%
(\cref{fig:metric_scatters}d). Its images thus prefer the destination prompt
almost as clearly as the original model's images of that prompt do.
Almost all compared methods fall short of half of the original model's
margin, and some even have a negative \clipmargin, so
their images are on average more similar to the source prompt.

\method keeps \qalign close to that of the original model
(\cref{tab:quality}); the slightly higher \qalign of \mace
is not significant (Wilcoxon signed-rank test, Holm-corrected).
Appendices~\ref{sec:supp_results}, \ref{sec:supp_qualitative}, \ref{sec:supp_training_time} and~\ref{sec:supp_ablations} provide all result values, ablations, a per-domain analysis of every method,
each method's editing time, and qualitative examples of every method.

\section{Limitations and conclusions}
\label{sec:conclusion}
\paragraph{Limitations and future work.}
\method relies on fine-tuning, making it slower than closed-form methods.
Incorporating closed-form steps into \method may improve efficiency.
In addition, we evaluate only one binding per model, leaving the binding of
multiple concepts in a single model for future work.
Finally, adversarial prompts may bypass the binding, and ensuring robustness
against them remains a challenge.
\paragraph{Conclusions.}
We introduced concept binding, editing a text-to-image model to generate a
concept with a target attribute. We proposed \method, which fine-tunes
a small part of the model, and \benchname, a benchmark for
evaluating concept binding. On \sdOneFour, \method binds concepts better
than all compared methods and generalizes to held-out prompts, while preserving
other concepts and image quality. We also applied \method to \sdxl and \flux (details and examples in \appref{sec:supp_large_models}).
We hope \benchname will support future research on concept binding.

\label{page:main_end}

\label{page:refs_start}

\section{LLM Usage Statement}
We used Claude (Anthropic) and GPT (OpenAI) models under the authors' close supervision, mainly as tools for code,
\LaTeX, literature search, drafting, wording and proofreading, and at most as consultants on the method and
experimental design. The research question, ideation, methodology and theoretical formulation are entirely the
authors' own.

{
    \small
    \fontsize{9}{10.5}\selectfont
    \bibliographystyle{ieeenat_fullname}
    \bibliography{main}

\begin{thebibliography}{45}
\providecommand{\natexlab}[1]{#1}
\providecommand{\url}[1]{\texttt{#1}}
\expandafter\ifx\csname urlstyle\endcsname\relax
  \providecommand{\doi}[1]{doi: #1}\else
  \providecommand{\doi}{doi: \begingroup \urlstyle{rm}\Url}\fi

\bibitem[Ban et~al.(2025)Ban, Wang, Zhou, Cheng, Gong, and
  Hsieh]{ban2024understanding}
Yuanhao Ban, Ruochen Wang, Tianyi Zhou, Minhao Cheng, Boqing Gong, and Cho-Jui
  Hsieh.
\newblock Understanding the impact of negative prompts: When and how do they
  take effect?
\newblock In \emph{Computer Vision -- ECCV 2024}, pages 190--206, Cham, 2025.
  Springer Nature Switzerland.

\bibitem[Berlin and Kay(1991)]{berlin1969basic}
Brent Berlin and Paul Kay.
\newblock \emph{Basic color terms: Their universality and evolution}.
\newblock Univ of California Press, 1991.

\bibitem[{Black Forest Labs}(2024)]{labs2024flux}
{Black Forest Labs}.
\newblock {FLUX}.
\newblock \url{https://github.com/black-forest-labs/flux}, 2024.

\bibitem[Chefer et~al.(2023)Chefer, Alaluf, Vinker, Wolf, and
  Cohen-Or]{chefer2023attend}
Hila Chefer, Yuval Alaluf, Yael Vinker, Lior Wolf, and Daniel Cohen-Or.
\newblock Attend-and-excite: Attention-based semantic guidance for
  text-to-image diffusion models.
\newblock \emph{ACM transactions on Graphics (TOG)}, 42\penalty0 (4):\penalty0
  1--10, 2023.

\bibitem[Chen et~al.(2024)Chen, YU, GE, Yao, Xie, Wang, Kwok, Luo, Lu, and
  Li]{chen2024pixart}
Junsong Chen, Jincheng YU, Chongjian GE, Lewei Yao, Enze Xie, Zhongdao Wang,
  James Kwok, Ping Luo, Huchuan Lu, and Zhenguo Li.
\newblock {PixArt-$\alpha$}: Fast training of diffusion transformer for
  photorealistic text-to-image synthesis.
\newblock In \emph{International Conference on Learning Representations}, pages
  57611--57640, 2024.

\bibitem[Deng et~al.(2026)Deng, Li, Xiao, Hui, and Ma]{deng2026forget}
Kaiyuan Deng, Gen Li, Yang Xiao, Bo Hui, and Xiaolong Ma.
\newblock Forget many, forget right: Scalable and precise concept unlearning in
  diffusion models.
\newblock In \emph{International Conference on Learning Representations}, pages
  109369--109392, 2026.

\bibitem[Dettmers et~al.(2023)Dettmers, Pagnoni, Holtzman, and
  Zettlemoyer]{dettmers2023qlora}
Tim Dettmers, Artidoro Pagnoni, Ari Holtzman, and Luke Zettlemoyer.
\newblock Qlora: Efficient finetuning of quantized llms.
\newblock In \emph{Advances in Neural Information Processing Systems}, pages
  10088--10115. Curran Associates, Inc., 2023.

\bibitem[Esser et~al.(2024)Esser, Kulal, Blattmann, Entezari, M\"{u}ller,
  Saini, Levi, Lorenz, Sauer, Boesel, Podell, Dockhorn, English, and
  Rombach]{esser2024scaling}
Patrick Esser, Sumith Kulal, Andreas Blattmann, Rahim Entezari, Jonas
  M\"{u}ller, Harry Saini, Yam Levi, Dominik Lorenz, Axel Sauer, Frederic
  Boesel, Dustin Podell, Tim Dockhorn, Zion English, and Robin Rombach.
\newblock Scaling rectified flow transformers for high-resolution image
  synthesis.
\newblock In \emph{Proceedings of the 41st International Conference on Machine
  Learning}, pages 12606--12633. PMLR, 2024.

\bibitem[Feng et~al.(2023)Feng, He, Fu, Jampani, Akula, Narayana, Basu, Wang,
  and Wang]{feng2023training}
Weixi Feng, Xuehai He, Tsu-Jui Fu, Varun Jampani, Arjun~Reddy Akula, Pradyumna
  Narayana, Sugato Basu, Xin~Eric Wang, and William~Yang Wang.
\newblock Training-free structured diffusion guidance for compositional
  text-to-image synthesis.
\newblock In \emph{The Eleventh International Conference on Learning
  Representations}, 2023.

\bibitem[Gandikota et~al.(2023)Gandikota, Materzynska, Fiotto-Kaufman, and
  Bau]{gandikota2023erasing}
Rohit Gandikota, Joanna Materzynska, Jaden Fiotto-Kaufman, and David Bau.
\newblock Erasing concepts from diffusion models.
\newblock In \emph{Proceedings of the IEEE/CVF International Conference on
  Computer Vision (ICCV)}, pages 2426--2436, 2023.

\bibitem[Gandikota et~al.(2024)Gandikota, Orgad, Belinkov, Materzy\'nska, and
  Bau]{gandikota2024unified}
Rohit Gandikota, Hadas Orgad, Yonatan Belinkov, Joanna Materzy\'nska, and David
  Bau.
\newblock Unified concept editing in diffusion models.
\newblock In \emph{Proceedings of the IEEE/CVF Winter Conference on
  Applications of Computer Vision (WACV)}, pages 5111--5120, 2024.

\bibitem[Heng and Soh(2023)]{heng2023selective}
Alvin Heng and Harold Soh.
\newblock Selective amnesia: A continual learning approach to forgetting in
  deep generative models.
\newblock In \emph{Advances in Neural Information Processing Systems}, pages
  17170--17194. Curran Associates, Inc., 2023.

\bibitem[Hertz et~al.(2023)Hertz, Mokady, Tenenbaum, Aberman, Pritch, and
  Cohen-Or]{hertz2023prompt}
Amir Hertz, Ron Mokady, Jay Tenenbaum, Kfir Aberman, Yael Pritch, and Daniel
  Cohen-Or.
\newblock Prompt-to-prompt image editing with cross-attention control.
\newblock In \emph{The Eleventh International Conference on Learning
  Representations}, 2023.

\bibitem[Hessel et~al.(2021)Hessel, Holtzman, Forbes, Le~Bras, and
  Choi]{hessel2021clipscore}
Jack Hessel, Ari Holtzman, Maxwell Forbes, Ronan Le~Bras, and Yejin Choi.
\newblock {CLIPS}core: A reference-free evaluation metric for image captioning.
\newblock In \emph{Proceedings of the 2021 Conference on Empirical Methods in
  Natural Language Processing}, pages 7514--7528, Online and Punta Cana,
  Dominican Republic, 2021. Association for Computational Linguistics.

\bibitem[Ho and Salimans(2021)]{ho2021classifierfree}
Jonathan Ho and Tim Salimans.
\newblock Classifier-free diffusion guidance.
\newblock In \emph{NeurIPS 2021 Workshop on Deep Generative Models and
  Downstream Applications}, 2021.

\bibitem[Ho et~al.(2020)Ho, Jain, and Abbeel]{ho2020denoising}
Jonathan Ho, Ajay Jain, and Pieter Abbeel.
\newblock Denoising diffusion probabilistic models.
\newblock In \emph{Advances in Neural Information Processing Systems}, pages
  6840--6851. Curran Associates, Inc., 2020.

\bibitem[Holm(1979)]{holm1979simple}
Sture Holm.
\newblock A simple sequentially rejective multiple test procedure.
\newblock \emph{Scandinavian journal of statistics}, pages 65--70, 1979.

\bibitem[Hu et~al.(2022)Hu, Shen, Wallis, Allen-Zhu, Li, Wang, Wang, and
  Chen]{hu2022lora}
Edward~J Hu, Yelong Shen, Phillip Wallis, Zeyuan Allen-Zhu, Yuanzhi Li, Shean
  Wang, Lu Wang, and Weizhu Chen.
\newblock Lo{RA}: Low-rank adaptation of large language models.
\newblock In \emph{International Conference on Learning Representations}, 2022.

\bibitem[Kumari et~al.(2023)Kumari, Zhang, Wang, Shechtman, Zhang, and
  Zhu]{kumari2023ablating}
Nupur Kumari, Bingliang Zhang, Sheng-Yu Wang, Eli Shechtman, Richard Zhang, and
  Jun-Yan Zhu.
\newblock Ablating concepts in text-to-image diffusion models.
\newblock In \emph{Proceedings of the IEEE/CVF International Conference on
  Computer Vision (ICCV)}, pages 22691--22702, 2023.

\bibitem[Labs et~al.(2025)Labs, Batifol, Blattmann, Boesel, Consul, Diagne,
  Dockhorn, English, English, Esser, Kulal, Lacey, Levi, Li, Lorenz, Müller,
  Podell, Rombach, Saini, Sauer, and Smith]{labs2025flux}
Black~Forest Labs, Stephen Batifol, Andreas Blattmann, Frederic Boesel, Saksham
  Consul, Cyril Diagne, Tim Dockhorn, Jack English, Zion English, Patrick
  Esser, Sumith Kulal, Kyle Lacey, Yam Levi, Cheng Li, Dominik Lorenz, Jonas
  Müller, Dustin Podell, Robin Rombach, Harry Saini, Axel Sauer, and Luke
  Smith.
\newblock {FLUX.1 Kontext}: Flow matching for in-context image generation and
  editing in latent space, 2025.

\bibitem[Li et~al.(2025)Li, Xiao, Ji, Deng, Hui, Guo, and Ma]{li2025sculpting}
Gen Li, Yang Xiao, Jie Ji, Kaiyuan Deng, Bo Hui, Linke Guo, and Xiaolong Ma.
\newblock Sculpting memory: Multi-concept forgetting in diffusion models via
  dynamic mask and concept-aware optimization.
\newblock In \emph{Proceedings of the IEEE/CVF International Conference on
  Computer Vision (ICCV)}, pages 19659--19668, 2025.

\bibitem[Li et~al.(2026)Li, Wang, Hu, Jiang, Tao, Hao, Ma, and
  Feng]{li2026speed}
Ouxiang Li, Yuan Wang, Xinting Hu, Houcheng Jiang, Jack Tao, Yanbin Hao, James
  Ma, and Fuli Feng.
\newblock {SPEED}: Scalable, precise, and efficient concept erasure for
  diffusion models.
\newblock In \emph{International Conference on Learning Representations}, pages
  66777--66803, 2026.

\bibitem[Lin et~al.(2014)Lin, Maire, Belongie, Hays, Perona, Ramanan,
  Doll{\'a}r, and Zitnick]{lin2014microsoft}
Tsung-Yi Lin, Michael Maire, Serge Belongie, James Hays, Pietro Perona, Deva
  Ramanan, Piotr Doll{\'a}r, and C.~Lawrence Zitnick.
\newblock Microsoft {COCO}: Common objects in context.
\newblock In \emph{Computer Vision -- ECCV 2014}, pages 740--755, Cham, 2014.
  Springer International Publishing.

\bibitem[Lin et~al.(2024)Lin, Pathak, Li, Li, Xia, Neubig, Zhang, and
  Ramanan]{lin2024evaluating}
Zhiqiu Lin, Deepak Pathak, Baiqi Li, Jiayao Li, Xide Xia, Graham Neubig,
  Pengchuan Zhang, and Deva Ramanan.
\newblock {Evaluating Text-to-Visual Generation with Image-to-Text Generation}.
\newblock In \emph{Proceedings of the European Conference on Computer Vision
  (ECCV)}, 2024.

\bibitem[Liu et~al.(2022)Liu, Ren, Lin, and Zhao]{liu2022pseudo}
Luping Liu, Yi Ren, Zhijie Lin, and Zhou Zhao.
\newblock Pseudo numerical methods for diffusion models on manifolds.
\newblock In \emph{International Conference on Learning Representations}, 2022.

\bibitem[Lu et~al.(2025)Lu, Zhou, Bao, Chen, Li, and Zhu]{lu2025dpm}
Cheng Lu, Yuhao Zhou, Fan Bao, Jianfei Chen, Chongxuan Li, and Jun Zhu.
\newblock {DPM-Solver++}: Fast solver for guided sampling of diffusion
  probabilistic models.
\newblock \emph{Machine Intelligence Research}, 22\penalty0 (4):\penalty0
  730--751, 2025.

\bibitem[Lu et~al.(2024)Lu, Wang, Li, Liu, and Kong]{lu2024mace}
Shilin Lu, Zilan Wang, Leyang Li, Yanzhu Liu, and Adams Wai-Kin Kong.
\newblock {MACE}: Mass concept erasure in diffusion models.
\newblock In \emph{Proceedings of the IEEE/CVF Conference on Computer Vision
  and Pattern Recognition (CVPR)}, pages 6430--6440, 2024.

\bibitem[Lyu et~al.(2024)Lyu, Yang, Hong, Chen, Jin, He, Xue, Han, and
  Ding]{lyu2024one}
Mengyao Lyu, Yuhong Yang, Haiwen Hong, Hui Chen, Xuan Jin, Yuan He, Hui Xue,
  Jungong Han, and Guiguang Ding.
\newblock One-dimensional adapter to rule them all: Concepts diffusion models
  and erasing applications.
\newblock In \emph{Proceedings of the IEEE/CVF Conference on Computer Vision
  and Pattern Recognition (CVPR)}, pages 7559--7568, 2024.

\bibitem[Nichol et~al.(2022)Nichol, Dhariwal, Ramesh, Shyam, Mishkin, Mcgrew,
  Sutskever, and Chen]{nichol2022glide}
Alexander~Quinn Nichol, Prafulla Dhariwal, Aditya Ramesh, Pranav Shyam, Pamela
  Mishkin, Bob Mcgrew, Ilya Sutskever, and Mark Chen.
\newblock {GLIDE}: Towards photorealistic image generation and editing with
  text-guided diffusion models.
\newblock In \emph{Proceedings of the 39th International Conference on Machine
  Learning}, pages 16784--16804. PMLR, 2022.

\bibitem[Nie et~al.(2025)Nie, Yao, Liu, Wang, and Bian]{nie2025erasing}
Hongyi Nie, Quanming Yao, Yang Liu, Zhen Wang, and Yatao Bian.
\newblock Erasing concept combination from text-to-image diffusion model.
\newblock In \emph{International Conference on Learning Representations}, pages
  49247--49267, 2025.

\bibitem[Orgad et~al.(2023)Orgad, Kawar, and Belinkov]{orgad2023editing}
Hadas Orgad, Bahjat Kawar, and Yonatan Belinkov.
\newblock Editing implicit assumptions in text-to-image diffusion models.
\newblock In \emph{Proceedings of the IEEE/CVF International Conference on
  Computer Vision (ICCV)}, pages 7053--7061, 2023.

\bibitem[Podell et~al.(2024)Podell, English, Lacey, Blattmann, Dockhorn,
  M\"{u}ller, Penna, and Rombach]{podell2023sdxl}
Dustin Podell, Zion English, Kyle Lacey, Andreas Blattmann, Tim Dockhorn, Jonas
  M\"{u}ller, Joe Penna, and Robin Rombach.
\newblock {SDXL}: Improving latent diffusion models for high-resolution image
  synthesis.
\newblock In \emph{International Conference on Learning Representations}, pages
  1862--1874, 2024.

\bibitem[Radford et~al.(2021)Radford, Kim, Hallacy, Ramesh, Goh, Agarwal,
  Sastry, Askell, Mishkin, Clark, Krueger, and Sutskever]{radford2021learning}
Alec Radford, Jong~Wook Kim, Chris Hallacy, Aditya Ramesh, Gabriel Goh,
  Sandhini Agarwal, Girish Sastry, Amanda Askell, Pamela Mishkin, Jack Clark,
  Gretchen Krueger, and Ilya Sutskever.
\newblock Learning transferable visual models from natural language
  supervision.
\newblock In \emph{Proceedings of the 38th International Conference on Machine
  Learning}, pages 8748--8763. PMLR, 2021.

\bibitem[Ramesh et~al.(2022)Ramesh, Dhariwal, Nichol, Chu, and
  Chen]{ramesh2022hierarchical}
Aditya Ramesh, Prafulla Dhariwal, Alex Nichol, Casey Chu, and Mark Chen.
\newblock Hierarchical text-conditional image generation with {CLIP} latents,
  2022.

\bibitem[Rando et~al.(2022)Rando, Paleka, Lindner, Heim, and
  Tramer]{rando2022red}
Javier Rando, Daniel Paleka, David Lindner, Lennart Heim, and Florian Tramer.
\newblock Red-teaming the {Stable Diffusion} safety filter.
\newblock In \emph{NeurIPS ML Safety Workshop}, 2022.

\bibitem[Rassin et~al.(2023)Rassin, Hirsch, Glickman, Ravfogel, Goldberg, and
  Chechik]{rassin2023linguistic}
Royi Rassin, Eran Hirsch, Daniel Glickman, Shauli Ravfogel, Yoav Goldberg, and
  Gal Chechik.
\newblock Linguistic binding in diffusion models: Enhancing attribute
  correspondence through attention map alignment.
\newblock In \emph{Advances in Neural Information Processing Systems}, pages
  3536--3559. Curran Associates, Inc., 2023.

\bibitem[Rombach et~al.(2022)Rombach, Blattmann, Lorenz, Esser, and
  Ommer]{rombach2022high}
Robin Rombach, Andreas Blattmann, Dominik Lorenz, Patrick Esser, and Bj\"orn
  Ommer.
\newblock High-resolution image synthesis with latent diffusion models.
\newblock In \emph{Proceedings of the IEEE/CVF Conference on Computer Vision
  and Pattern Recognition (CVPR)}, pages 10684--10695, 2022.

\bibitem[Saharia et~al.(2022)Saharia, Chan, Saxena, Li, Whang, Denton,
  Ghasemipour, Gontijo~Lopes, Karagol~Ayan, Salimans, Ho, Fleet, and
  Norouzi]{saharia2022photorealistic}
Chitwan Saharia, William Chan, Saurabh Saxena, Lala Li, Jay Whang, Emily~L
  Denton, Kamyar Ghasemipour, Raphael Gontijo~Lopes, Burcu Karagol~Ayan, Tim
  Salimans, Jonathan Ho, David Fleet, and Mohammad Norouzi.
\newblock Photorealistic text-to-image diffusion models with deep language
  understanding.
\newblock In \emph{Advances in Neural Information Processing Systems}, pages
  36479--36494. Curran Associates, Inc., 2022.

\bibitem[Wang et~al.(2024)Wang, Bai, Tan, Wang, Fan, Bai, Chen, Liu, Wang, Ge,
  Fan, Dang, Du, Ren, Men, Liu, Zhou, Zhou, and Lin]{wang2024qwen2vl}
Peng Wang, Shuai Bai, Sinan Tan, Shijie Wang, Zhihao Fan, Jinze Bai, Keqin
  Chen, Xuejing Liu, Jialin Wang, Wenbin Ge, Yang Fan, Kai Dang, Mengfei Du,
  Xuancheng Ren, Rui Men, Dayiheng Liu, Chang Zhou, Jingren Zhou, and Junyang
  Lin.
\newblock Qwen2-vl: Enhancing vision-language model's perception of the world
  at any resolution, 2024.

\bibitem[Wilcoxon(1945)]{wilcoxon1945individual}
Frank Wilcoxon.
\newblock Individual comparisons by ranking methods.
\newblock \emph{Biometrics bulletin}, 1\penalty0 (6):\penalty0 80--83, 1945.

\bibitem[Wu et~al.(2025)Wu, Li, Zhou, Lin, Gao, Yan, ming Yin, Bai, Xu, Chen,
  Chen, Tang, Zhang, Wang, Yang, Yu, Cheng, Liu, Li, Zhang, Meng, Wei, Ni,
  Chen, Cao, Peng, Qu, Wu, Wang, Yu, Wen, Feng, Xu, Wang, Zhang, Zhu, Wu, Cai,
  and Liu]{wu2025qwen}
Chenfei Wu, Jiahao Li, Jingren Zhou, Junyang Lin, Kaiyuan Gao, Kun Yan, Sheng
  ming Yin, Shuai Bai, Xiao Xu, Yilei Chen, Yuxiang Chen, Zecheng Tang, Zekai
  Zhang, Zhengyi Wang, An Yang, Bowen Yu, Chen Cheng, Dayiheng Liu, Deqing Li,
  Hang Zhang, Hao Meng, Hu Wei, Jingyuan Ni, Kai Chen, Kuan Cao, Liang Peng,
  Lin Qu, Minggang Wu, Peng Wang, Shuting Yu, Tingkun Wen, Wensen Feng,
  Xiaoxiao Xu, Yi Wang, Yichang Zhang, Yongqiang Zhu, Yujia Wu, Yuxuan Cai, and
  Zenan Liu.
\newblock {Qwen-Image} technical report, 2025.

\bibitem[Wu et~al.(2024)Wu, Zhang, Zhang, Chen, Liao, Li, Gao, Wang, Zhang,
  Sun, Yan, Min, Zhai, and Lin]{wu2023qalign}
Haoning Wu, Zicheng Zhang, Weixia Zhang, Chaofeng Chen, Liang Liao, Chunyi Li,
  Yixuan Gao, Annan Wang, Erli Zhang, Wenxiu Sun, Qiong Yan, Xiongkuo Min,
  Guangtao Zhai, and Weisi Lin.
\newblock {Q-Align}: Teaching {LMM}s for visual scoring via discrete
  text-defined levels.
\newblock In \emph{Proceedings of the 41st International Conference on Machine
  Learning}, pages 54015--54029. PMLR, 2024.

\bibitem[Yang et~al.(2024)Yang, Hui, Yuan, Gong, and Cao]{yang2024sneakyprompt}
Yuchen Yang, Bo Hui, Haolin Yuan, Neil Gong, and Yinzhi Cao.
\newblock {SneakyPrompt}: Jailbreaking text-to-image generative models.
\newblock In \emph{2024 IEEE Symposium on Security and Privacy (SP)}, pages
  897--912, 2024.

\bibitem[Yoon et~al.(2025)Yoon, Yu, Patil, Yao, and Bansal]{yoon2025safree}
Jaehong Yoon, Shoubin Yu, Vaidehi~Ramesh Patil, Huaxiu Yao, and Mohit Bansal.
\newblock Safree: Training-free and adaptive guard for safe text-to-image and
  video generation.
\newblock In \emph{International Conference on Learning Representations}, pages
  56439--56465, 2025.

\bibitem[Zhang et~al.(2024)Zhang, Wang, Xu, Wang, and Shi]{zhang2024forget}
Gong Zhang, Kai Wang, Xingqian Xu, Zhangyang Wang, and Humphrey Shi.
\newblock {Forget-Me-Not}: Learning to forget in text-to-image diffusion
  models.
\newblock In \emph{Proceedings of the IEEE/CVF Conference on Computer Vision
  and Pattern Recognition (CVPR) Workshops}, pages 1755--1764, 2024.

\end{thebibliography}
}

\ifsupp
\clearpage
\input{sections/supplementary}
\fi

\end{document}